\pdfoutput=1

\documentclass[10pt,twocolumn,letterpaper]{article}

\usepackage[pagenumbers]{cvpr} 

\usepackage[T1]{fontenc}

\usepackage{microtype}

\usepackage{afterpage}

\usepackage{multirow}

\renewcommand{\rmdefault}{cmr}
\renewcommand{\sfdefault}{cmss}
\renewcommand{\ttdefault}{cmtt}
\renewcommand{\bfdefault}{bx}
\normalfont
\renewcommand{\bf}{\normalfont\bfseries\sffamily}
\DeclareTextFontCommand{\textbf}{\bfseries\sffamily}
\makeatletter
\renewcommand\paragraph{\@startsection{paragraph}{4}{\z@}%
  {3.25ex \@plus1ex \@minus.2ex}{-1em}{\normalfont\normalsize\bfseries\sffamily}}
\makeatother
\usepackage{adjustbox}
\usepackage{float}
\definecolor{cvprblue}{rgb}{0.21,0.49,0.74}
\usepackage[pagebackref,breaklinks,colorlinks,allcolors=cvprblue]{hyperref}
\hypersetup{pdftitle={AnchorWAM: Imagining Key Events for Faster and Reliable Robotic Manipulation},pdfauthor={Jiaming Huang, Sicheng He, Sunlai Chen, Haoyi Jiang, Qi Lu, Yi Pan, Zhewen Zou, Qiuting Yu, Jun Zhang, Wenqi Zhang, Xuhong Zhang, Jie Zhang, Zeke Wang}}

\def\confName{CVPR}
\def\confYear{2027}

\title{AnchorWAM: Imagining Key Events for Faster and Reliable Robotic Manipulation}

\usepackage[most]{tcolorbox}

\definecolor{metablue}{HTML}{0F6FD6}
\definecolor{metafg}{HTML}{1C2B33}

\newcommand{\labdisplayname}{OmniAI Group of ZJU ACES Lab}
\newcommand{\universityname}{Zhejiang University}

\newcommand{\fmauthor}[2]{\mbox{\sffamily\bfseries #1$^{#2}$}}
\newcommand{\fmauthors}{%
  \fmauthor{Jiaming Huang}{1},
  \fmauthor{Sicheng He}{1},
  \fmauthor{Sunlai Chen}{1},
  \fmauthor{Haoyi Jiang}{1},
  \fmauthor{Qi Lu}{1},
  \fmauthor{Yi Pan}{1},
  \fmauthor{Zhewen Zou}{1},
  \fmauthor{Qiuting Yu}{1},
  \fmauthor{Jun Zhang}{1},
  \fmauthor{Wenqi Zhang}{1},
  \fmauthor{Xuhong Zhang}{1},
  \fmauthor{Jie Zhang}{1},
  \fmauthor{Zeke Wang}{1}}
\newcommand{\fmaffiliations}{$^{1}$Zhejiang University}
\newcommand{\fmmetadata}{%
  {\small
    {\sffamily\bfseries Correspondence:} %
    \href{mailto:happier.huang@gmail.com}{%
      \textcolor{metablue}{\texttt{happier.huang@gmail.com}}}\par
    {\sffamily\bfseries Date:} December 2026\par
  }}

\newcommand{\fmabstract}{%
World action models (WAMs) jointly learn future frames and actions, but they imagine and act at the fixed pace of the demonstrations, leaving the approach to a grasp or release without an explicit goal.
We find that task success is most sensitive to the actions around such key events: accelerating one execution raises the failure rate by 9.4 percentage points when it contains a key event, but only by 1.7 points otherwise.
Building on this finding, we introduce \textbf{AnchorWAM}, which uses key events both to set the pace of execution and to provide the goal of the actions.
First, \textit{anchor-aware progressive acceleration} samples training targets farther apart when away from key events while preserving the original pace around them, so that motions take fewer control steps.
Second, \textit{anchor tokens} predict the visual features of the next key frame and condition both future-frame prediction and the action expert, guiding the approach toward it.
Together, they make execution faster and more reliable, with no future-frame generation or teacher encoder at inference.
Across LIBERO, LIBERO-Plus, and RoboCasa, AnchorWAM reduces model calls per successful episode by \textbf{23.7\%--35.3\%}.
Success reaches 97.80\% on LIBERO and improves by \textbf{10.37} and \textbf{8.25} percentage points on LIBERO-Plus and RoboCasa, respectively.
On a real robot, completion time falls from 40.1\,s to 26.3\,s (\textbf{34.4\%} shorter), while success rises from 75\% to 90\%.}

\DeclareTextFontCommand{\fmstrong}{\sffamily\bfseries}

\newcommand{\fmfirstheader}{%
  \vbox to 0pt{%
    \vss
    \hbox to \linewidth{%
      {\small\sffamily\bfseries\color{metablue}\labdisplayname}%
      \hfil
      \includegraphics[height=0.72cm]{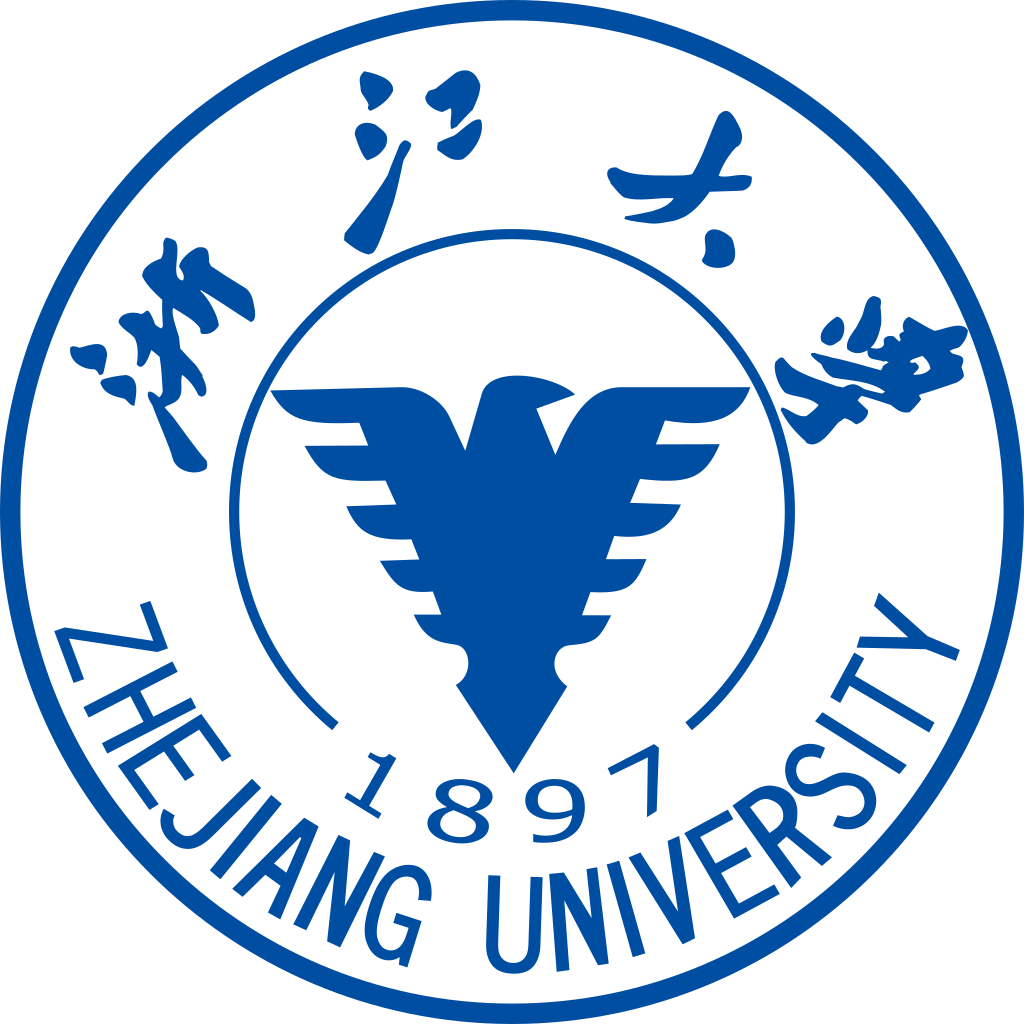}%
    }%
    \kern 3pt
    {\color{black}\hrule height 1pt}%
    \kern 20pt
  }%
  \nointerlineskip
  \kern 5pt
}

\newcommand{\fmbrandbanner}{%
  \noindent
  \begin{minipage}[c]{0.68\linewidth}
    \raggedright
    {\Large\sffamily\bfseries\color{metablue}\labdisplayname\par}
    \vspace{0.06cm}
    {\small\sffamily\color{metafg}\universityname\par}
  \end{minipage}%
  \hfill
  \begin{minipage}[c]{0.28\linewidth}
    \raggedleft
    \includegraphics[height=1.45cm]{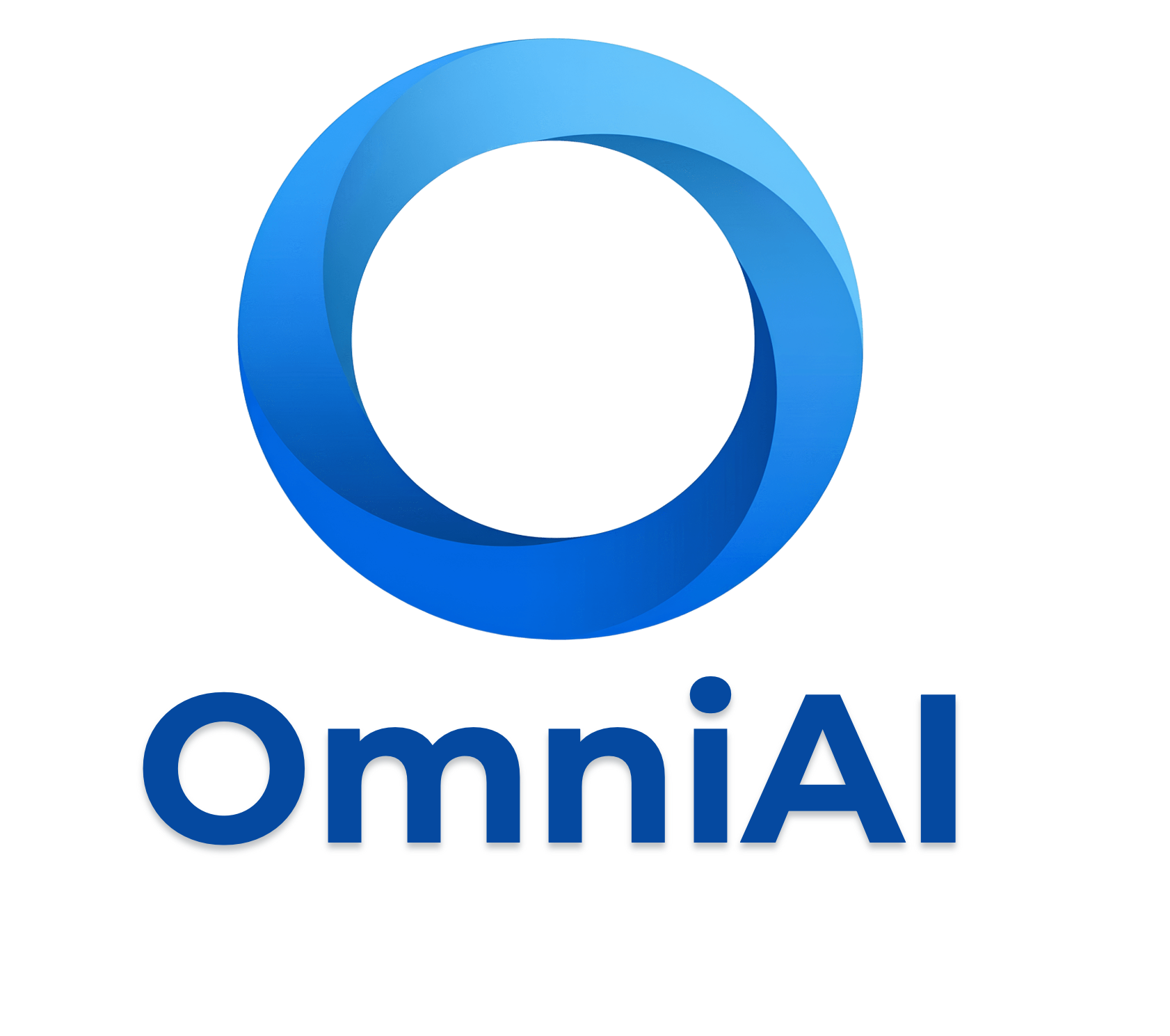}%
  \end{minipage}%
}

\makeatletter
\renewcommand{\maketitle}{%
  \twocolumn[{%
    \begingroup
      \renewcommand{\rmdefault}{cmr}%
      \renewcommand{\sfdefault}{cmss}%
      \renewcommand{\ttdefault}{cmtt}%
      \renewcommand{\bfdefault}{bx}
      \normalfont\normalsize
      \setlength{\parindent}{0pt}%
      \setlength{\parskip}{0pt}%

      \fmfirstheader

      \begin{tcolorbox}[
        enhanced,
        frame hidden,
        arc=10pt,
        colback=metablue!8,
        left=0.5cm,
        right=0.5cm,
        top=0.5cm,
        bottom=0.5cm,
        grow to left by=1.5pt,
        grow to right by=1.5pt,
        before skip=0pt,
        after skip=0pt
      ]
        \setlength{\parindent}{0pt}%
        \setlength{\parskip}{0pt}%

        {%
          \raggedright
          \hyphenpenalty=10000
          \exhyphenpenalty=10000

          \fmbrandbanner\par
          \vskip 0.35cm

          {%
            \color{black}%
            \fontsize{20.74}{19.42}%
            \usefont{T1}{cmss}{bx}{n}%
            \@title\par
          }%
          \vskip 0.25cm

          {\color{metablue}\fmauthors\par}%
          \vskip 0.2cm
          {\color{metablue}\fmaffiliations\par}%
        }%

        \vskip 0.5cm

        {%
          \normalfont\normalsize
          \color{metafg}%
          \let\textbf\fmstrong
          \fmabstract\par
        }%

        \vskip 0.5cm
        \fmmetadata
      \end{tcolorbox}%

      \vskip 0.38cm
    \endgroup
  }]%
}
\makeatother

\begin{document}
\maketitle
\section{Introduction}
\label{sec:intro}

\begin{figure*}[t]
  \centering
  \includegraphics[width=\linewidth]{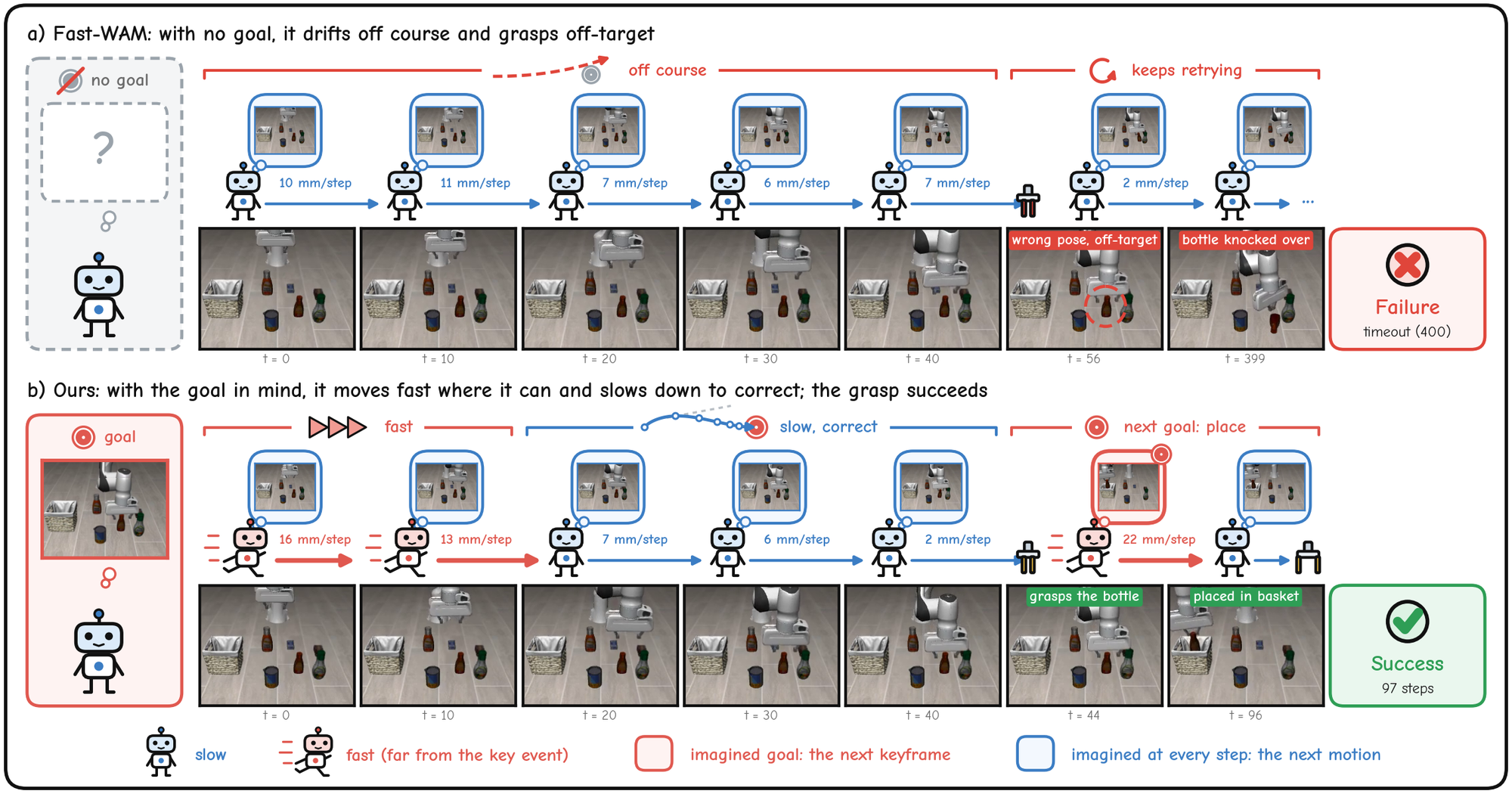}
  \caption{\textbf{With and without the key frame as a goal} (same task and initial state).
  (a) Fast-WAM imagines only the next short motion (blue); with no goal, it drifts and misses the grasp at step 56.
  (b) AnchorWAM first imagines the next key frame (red), moves quickly when far from the grasp, slows down near it, and finishes in 97 steps.
  Numbers: displacement per control step (mm).}
  \label{fig:teaser}
\end{figure*}

\begin{figure}[t]
  \centering
  \includegraphics[width=\linewidth]{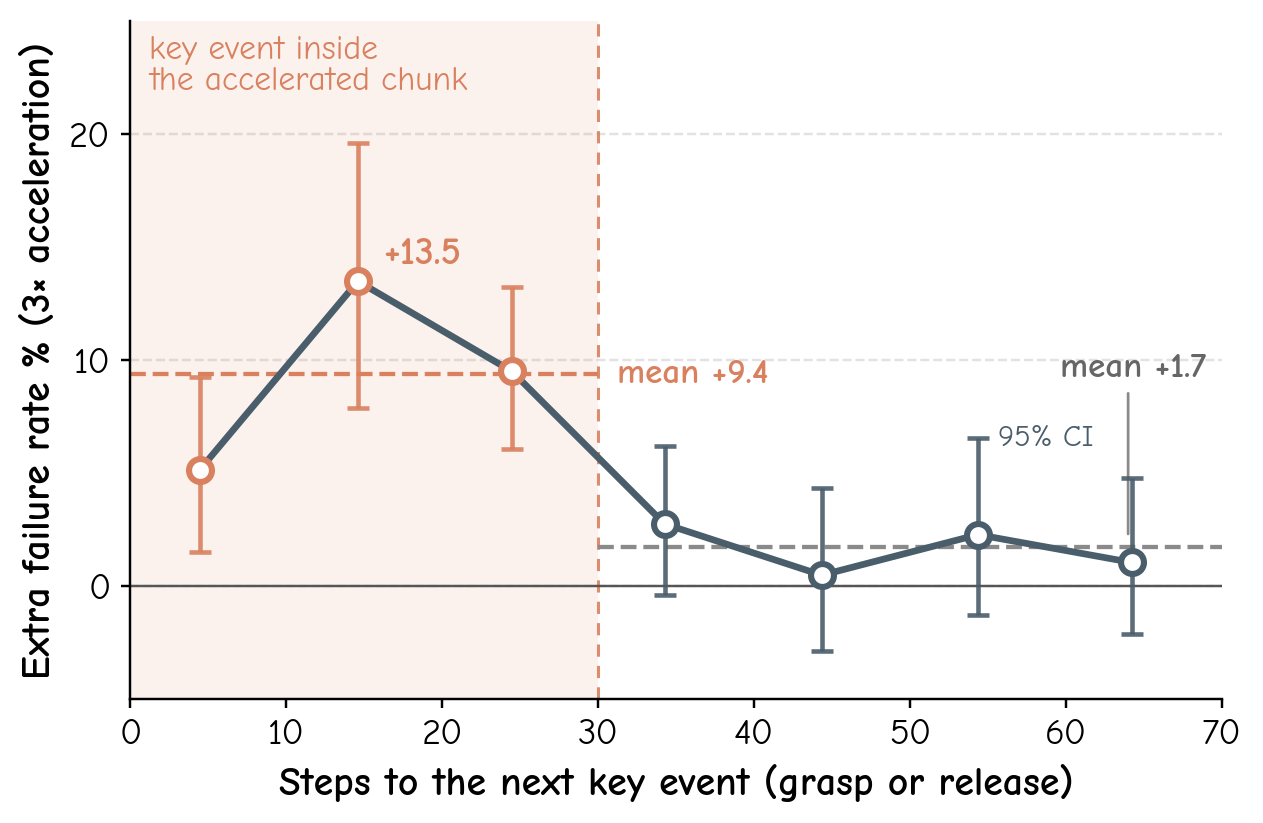}
  \caption{\textbf{Cost of acceleration.}
  Excess failure rate of Fast-WAM when one execution is accelerated 3$\times$, with (shaded) or without a key event in it; error bars: 95\% CIs.}
  \label{fig:probe}
\end{figure}

World action models (WAMs) use pretrained video models to jointly learn future frames and actions, enabling a robot to first imagine the outcome of its motion and then act on it~\cite{li2026causal,yuan2026fast}.
At each planning cycle, a WAM imagines a stretch of the future from the current observation and predicts an action chunk; the robot executes part of the chunk and replans from a new observation.
Benefiting from the physical and semantic priors of video pretraining, this ``imagine first, then act'' paradigm has achieved strong performance on a variety of manipulation tasks.

However, existing WAMs imagine only the next short stretch of motion.
During training, future frames and actions are sampled from demonstrations at a fixed interval, so an action chunk covers only a few dozen frames ahead.
When the next grasp or placement lies beyond these frames, the imagination of the model does not contain the moment at which it happens, and the approaching motion has no clear position to align with.
\Cref{fig:teaser}(a) gives an example.
In a task that requires putting a bottle into a basket, Fast-WAM keeps moving toward the bottle for the first 40 steps, but for most of the approach, its imagination does not contain the gripper holding the bottle, and its path gradually drifts.
When the gripper descends at step 56, its pose is already off, and the grasp misses; the subsequent retries knock the bottle over, and the task eventually times out.
The error thus does not arise at the moment of grasping, but already during the approach.

To give the approaching motion a clear goal, a WAM needs to know, before arriving, what the scene looks like when the next grasp or placement happens.
We call moments such as grasping, releasing, and the onset of contact in pushing or pulling \emph{key events}, and the frame at which a key event occurs the \emph{key frame}.
This raises a central question: \emph{Can a WAM imagine the next key frame before reaching the key event, and use it to guide its subsequent imagination and actions?}

Key events also determine where a task tolerates a faster pace.
To examine this, we accelerate one execution of Fast-WAM by 3$\times$, completing in 10 control steps the motion that originally takes 30 steps, while leaving the remaining executions unchanged.
Each accelerated run is compared with an original-pace run from the same initial state and with the same random seed.
Across 40 LIBERO tasks and 5{,}000 runs, the failure rate rises by 9.4 percentage points when the accelerated execution contains a grasp or release, compared with only 1.7 points otherwise (\cref{fig:probe}).
This result shows two things.
First, success is most sensitive to the actions around grasps and releases, so the original pace should be preserved there.
Second, motions far from key events can be executed 3$\times$ faster with little effect on success, so these motions have much room for compression.

We therefore propose \textbf{AnchorWAM}, a world action model built on Fast-WAM~\cite{yuan2026fast} that organizes both its goal and its pace around key events.
\emph{Our key idea is to let the model first imagine the next key frame, then imagine and execute the subsequent motion toward it, while moving faster far from key events.}
First, to answer the question above, \textit{anchor tokens} imagine the next key frame.
We add a set of anchor tokens to the video expert and train them to predict the DINOv3~\cite{simeoni2025dinov3} features of the next key frame.
The model predicts the key frame first and then imagines the subsequent frames and generates actions conditioned on it: both the prediction of future frames and the action expert read these tokens through attention.
When imagining the upcoming motion, the model therefore already knows the key frame that the motion leads to, and the generated actions align toward it.
In \cref{fig:teaser}(b), while the gripper is approaching the bottle, AnchorWAM already knows what the gripper holding the bottle looks like.
Our analysis confirms that the model imagines the key frame in advance: 43 control steps before a grasp, the predicted frame already shows the gripper enclosing the target object, and once the grasp is completed, the prediction immediately turns to the next release.
Ablations verify this design: adding anchor tokens alone, without changing the execution pace, raises the success rate by 4.80 and 5.25 percentage points on LIBERO-Plus and RoboCasa, respectively, with almost no change in control steps.

Second, following the acceleration experiment, \textit{anchor-aware progressive acceleration} keeps the original pace around key events and moves faster elsewhere.
It resamples the demonstrations: far from the next key event, each step of future frames and actions spans more demonstration frames; as the key event approaches, sampling returns to the original frame rate (\cref{fig:teaser}(b): 16 and 13\,mm per step far from the grasp, dropping to 7, 6, and 2\,mm near it).
Because future frames and actions are sampled along the same timeline, the model imagines farther ahead and acts faster at the same time.
An action chunk of the same length therefore covers a longer motion: on LIBERO episodes solved by both methods, control steps decrease by 24.4\% and, under a fixed replanning interval, model calls by 23.5\%.
Where to stride longer matters: using the same interval everywhere lowers the success rate below that of Fast-WAM, whereas enlarging the interval only far from key events still saves 24\%--33\% of the steps and raises the success rate above that of Fast-WAM.
On a real robot, the time spent on transfer motions is shortened by 40.0\%, while the time for grasping and placing remains nearly unchanged.
As in Fast-WAM, the imagination of AnchorWAM comes from future-frame supervision during training; at inference, AnchorWAM neither generates future frames nor runs DINOv3.
Related work on faster execution~\cite{guo2025demospeedup,arachchige2025sail,dai2026skip,jeon2026pacevla,guo2026splinewam} is discussed in the supplementary material.

\textit{To summarize, our main contributions are:}
\begin{itemize}[itemsep=1.5pt, topsep=1.5pt, leftmargin=20pt]
  \item[(1)] \textit{Success Is Most Sensitive to Key Events}: We show that the cost of accelerating an execution depends on whether it contains a key event. Across 5{,}000 runs, the failure rate rises by \textbf{9.4} percentage points when the execution contains a grasp or release, compared with only \textbf{1.7} points otherwise.
  \item[(2)] \textit{Key-Frame-Anchored World Action Model}: We propose AnchorWAM, which first imagines the next key frame and uses it to guide the subsequent imagination and actions. Anchor tokens predict the next key frame and condition both future-frame prediction and the action expert on it, while anchor-aware progressive acceleration takes longer strides far from key events and returns to the original pace near them. Together, these components enable more accurate and faster execution without generating future frames or running the teacher encoder at inference.
  \item[(3)] \textit{Extensive Experiments and Analysis}: AnchorWAM improves the success rate by \textbf{10.37} and \textbf{8.25} percentage points on LIBERO-Plus (zero-shot) and RoboCasa, respectively, and reaches \textbf{97.80\%} on standard LIBERO (97.20\% for Fast-WAM). Under the same replanning interval, it reduces model calls per successful episode by \textbf{23.7\%--35.3\%}. Ablations show that both components raise the success rate, with anchor tokens contributing more, and that the efficiency gain comes from progressive acceleration. On a real robot, it raises the success rate from \textbf{75\%} to \textbf{90\%} and shortens the completion time from 40.1\,s to 26.3\,s (\textbf{34.4\%} shorter).
\end{itemize}

\section{Preliminaries}
\label{sec:prelim}

\paragraph{World action models.}
WAMs jointly learn future visual states and robot actions with a pretrained video generation model~\cite{li2026causal,yuan2026fast}; we build on Fast-WAM~\cite{yuan2026fast}.
Given the current observation $o_t$, the robot state $x_t$, and the language instruction $\ell$, the video expert encodes the observation and the instruction into a representation $\phi_t$, and the action expert, conditioned on $\phi_t$ and $x_t$, generates an action chunk $\mathbf{A}_t=(a_{t,1},\ldots,a_{t,H})$ of length $H$.
Future video frames supervise the model only during training; at inference, the video expert encodes the current observation and the instruction in a single forward pass.
Both experts are trained with flow matching~\cite{lipman2022flow}: for a target $y$ (future video latents or an action chunk) with conditioning input $c$, noise $\epsilon\sim\mathcal{N}(0,I)$, flow time $u\in[0,1]$, and $y_u=(1-u)\,\epsilon+u\,y$,
\begin{equation}
  \mathcal{L}_{\mathrm{FM}}(y;c)
  =\mathbb{E}_{u,\epsilon}\big\|v_\theta(y_u,u,c)-(y-\epsilon)\big\|_2^2 .
  \label{eq:fm}
\end{equation}
Applying \cref{eq:fm} to video latents and to action chunks yields the video loss $\mathcal{L}_{\mathrm{video}}$ and the action loss $\mathcal{L}_{\mathrm{action}}$.

\paragraph{Fixed execution pace.}
Demonstrations are sampled frame by frame, so an action chunk of $H$ control steps always spans $H$ demonstration frames.
At deployment, the policy executes the first $k$ control steps of the chunk and replans from a new observation.
AnchorWAM keeps this receding-horizon execution but changes the spacing of adjacent targets along the demonstration timeline, so that the same $k$ control steps cover different numbers of demonstration frames at different stages.

\section{AnchorWAM}
\label{sec:method}

\begin{figure*}[t]
  \centering
  \includegraphics[width=\linewidth]{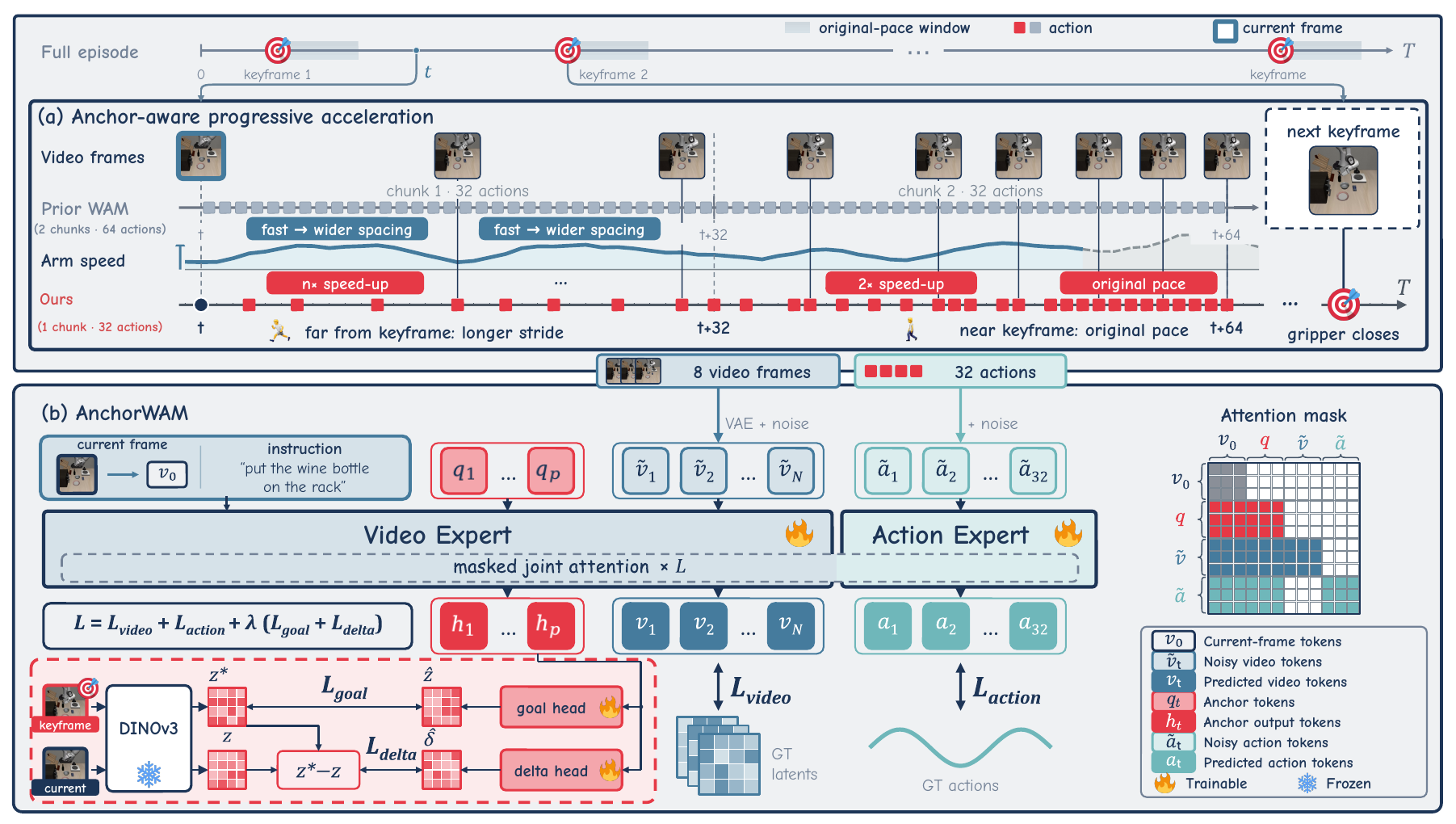}
  \caption{\textbf{Overview of AnchorWAM.}
  (a) Anchor-aware progressive acceleration: the stride, \ie, the number of demonstration frames covered by one control step, grows with the number of frames remaining until the next anchor and with the local speed, and returns to 1 near the anchor, so one 32-action chunk covers what a prior WAM covers with two.
  (b) Anchor tokens ($q$) are encoded with the current frame and the instruction; their outputs ($h$) predict the DINOv3 features of the next anchor frame and condition the action expert. DINOv3 is training-only.}
  \label{fig:method}
\end{figure*}

AnchorWAM is anchored on upcoming key events (\cref{fig:method}).
We call the demonstration frame at which a key event occurs an anchor frame; it plays two roles during training.
As a visual target, it supervises a set of anchor tokens that predict its features and condition the subsequent imagination and actions (\cref{sec:anchors}).
As a pacing signal, it sets the sampling stride of the demonstration, which grows with the number of frames remaining until the next anchor and returns to the original pace around it (\cref{sec:compression}).

\subsection{Problem Setup}
\label{sec:setup}

A demonstration is denoted by $\tau=\{(o_t,x_t,u_t,g_t)\}_{t=0}^{T-1}$, where $o_t$ contains the images from $V$ camera views, $x_t$ is the robot state, $u_t=(p_t,R_t)$ is the target pose (position and rotation) sent to the controller at frame $t$, and $g_t$ is the gripper command.
Positions and distances on the demonstration timeline are measured in demonstration frames, whereas the policy acts in control steps; the two are connected by the stride, \ie, the number of demonstration frames covered by one control step.
For a training sample with current frame $t$, the $j$-th action of a chunk corresponds to a position $s_j$ on this timeline, and AnchorWAM spaces these positions non-uniformly.

\subsection{Key Anchors and Anchor Tokens}
\label{sec:anchors}

\paragraph{Key anchors.}
We mark the demonstration frames at which key events occur, \ie, the closing or opening of the gripper and the onset of contact, as key anchors; these anchor frames are the key frames of \cref{sec:intro}, and their indices form the set $\mathcal{A}$.
Gripper events are detected from the demonstrated gripper commands, and pairs of switches that occur too close to each other are filtered out.
This rule is simple and effective, and we verified the detected events by manual inspection.
The supplementary material further analyzes the rationale for this choice of key frames, its limitations, and its effect on model performance.
For a position $s$ on the demonstration timeline, the index of the next anchor $e(s)$ and the number of remaining demonstration frames $r(s)$ are
\begin{equation}
  e(s)=\min\{i\in\mathcal{A}:i>s\},\qquad r(s)=e(s)-s .
  \label{eq:next-anchor}
\end{equation}
The frame $e(s)$ provides the visual target, and $r(s)$ determines the sampling stride; if no anchor follows, we set $e(s)=T$ and use the last frame $T-1$ for visual supervision.

\paragraph{Anchor tokens.}
We add $P$ learnable anchor tokens $q_{1:P}$ to the video expert and encode them together with the tokens of the current frame and the language instruction, denoting their outputs by $h_{t,1:P}$.
During training, a frozen DINOv3 extracts features from the current frame and from the next anchor frame; each of the $V$ views is pooled into an $n\times n$ grid, giving $P=Vn^2$ local descriptors, one for each anchor token, which are reduced by principal component analysis and $L_2$-normalized.
For a grid cell, let $h$ be the output of the corresponding anchor token, and let $z$ and $z^\star$ be the teacher features of the current frame and of the anchor frame.
Two prediction heads estimate the target appearance and its change $\delta^\star=z^\star-z$:
\begin{equation}
  \hat{z}=f_{\mathrm{goal}}(h),\qquad
  \hat{\delta}=f_{\mathrm{delta}}(h).
  \label{eq:heads}
\end{equation}
Both the future-frame tokens and the action expert read the anchor-token outputs through attention, so the subsequent imagination and the actions are conditioned on the predicted anchor frame.
Even when the next anchor lies beyond the span of the current action chunk, it still provides a visual target for the ongoing approach.
At inference, the anchor-token outputs are updated from the latest observation, without decoding future images or running the teacher encoder.

\subsection{Anchor-Aware Progressive Acceleration}
\label{sec:compression}

\begin{figure}[t]
  \centering
  \includegraphics[width=\linewidth]{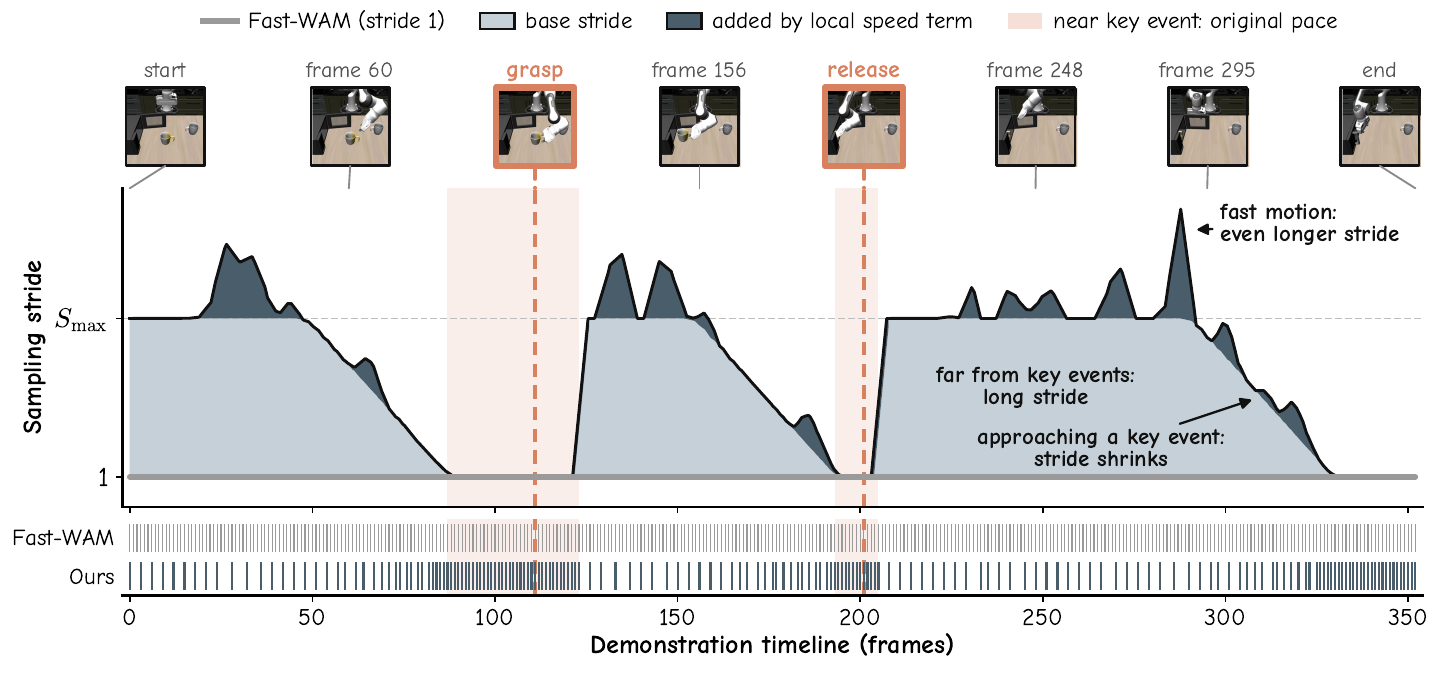}
  \caption{\textbf{Sampling stride along one demonstration.}
  The base stride (light) grows with the number of frames remaining until the next key event and returns to 1 in the original-pace windows (shaded); the local speed term (dark) further enlarges it where the demonstration moves fast.
  Bottom: frames sampled by Fast-WAM and AnchorWAM.}
  \label{fig:stride}
\end{figure}

\paragraph{Base stride.}
During training, we adjust the spacing of adjacent control targets along the demonstration.
Within $G$ frames after an anchor, the stride is fixed to 1 to preserve the motion right after contact is established or released.
Elsewhere, the base stride is determined by the number of frames $r$ remaining until the next anchor:
\begin{equation}
  \sigma_r(r)=\operatorname{clip}\!\left(1+\frac{r-R_1}{R_0},\,1,\,S_{\max}\right).
  \label{eq:base-stride}
\end{equation}
The last $R_1$ frames before an anchor keep the original pace (stride 1) for the final alignment motions; farther away, the base stride grows by 1 for every $R_0$ demonstration frames until it reaches the upper bound $S_{\max}$.
The original-pace windows $R_1$ and $G$ are set separately for each anchor type, with longer windows for grasps than for releases.
We select the stride bound and the windows by comparing the replay success rate and the step savings of the resampled demonstrations (see the supplementary material).

\paragraph{Local speed term.}
The base stride depends only on the number of frames remaining until the next anchor, so it cannot distinguish different kinds of motion within the same segment.
The demonstration itself offers a cue that requires no annotation: demonstrators move quickly in free space and naturally slow down where care is needed.
We therefore modulate the stride with the local relative speed of the demonstration, further enlarging it where the demonstration is locally fast and keeping the base stride where it is locally slow.
Let $\bar{v}(s)$ be the speed obtained by smoothing the displacement between adjacent target positions with a moving average; its ratio $\rho(s)$ to the median over a neighborhood measures how fast the demonstration moves at $s$ relative to its surroundings:
\begin{equation}
  \begin{gathered}
  \rho(s)=\frac{\bar{v}(s)}{\operatorname{median}_{|s'-s|\le W_v}\bar{v}(s')},\\
  \sigma(s)=\min\!\Big(S'_{\max},\,1+\big(\sigma_r(r)-1\big)\operatorname{clip}\big(\rho(s)^{\gamma},1,C_{\max}\big)\Big).
  \end{gathered}
  \label{eq:speed}
\end{equation}
Here $W_v$ is the half-width of the neighborhood, $\gamma$ an exponent, $C_{\max}$ the upper bound of the speed coefficient, and $S'_{\max}$ the upper bound of the final stride.
The anchors thus decide which intervals must keep the original pace, and the local speed decides how much to accelerate within the remaining intervals.
Because the coefficient is at least 1 and has no effect in the original-pace windows before anchors, where $\sigma_r=1$, or in the windows after anchors, where $\sigma(s)=1$, the speed term never affects the fine motions around key events.
Without this term, the stride reduces to the base stride $\sigma_r$ (light area in \cref{fig:stride}); the supplementary material quantifies the contribution of this term.

\paragraph{Sampling the action chunk.}
Starting from $s_0=t-1$, we advance the $j$-th sampling position with the actual stride $\Delta_j$ and map it to the nearest demonstration frame $i_j$:
\begin{equation}
  s_j=s_{j-1}+\Delta_j,\qquad i_j=\lfloor s_j+0.5\rfloor .
  \label{eq:recursion}
\end{equation}
$\Delta_j$ is the stride at the current position, shrunk when the translation between adjacent targets exceeds a threshold $J$, which keeps each step within what the robot controller can track, and truncated at the last frame of the demonstration.
The target pose and gripper command are read from the selected frames, and the video expert selects its supervision frames along the same timeline, so that the predicted future frames and the actions correspond to the same segment of the demonstration.
An action chunk can thus first cover a long stretch of the approach and then return to the original pace once it enters the window of an anchor.
\Cref{fig:stride} shows the resulting stride along one demonstration.
All hyperparameters and the action encoding are given in the supplementary material.

\paragraph{Execution.}
The policy uses the same replanning interval throughout a task: it predicts an action chunk of $H$ control steps, executes the first $k$, and uses the $k$-th target as the reference for the next chunk.
Because the training stride varies with the remaining frames, the same $k$ control steps cover more demonstration frames far from an anchor and return to the original pace near it, guided by the predicted visual target.

\subsection{Training Objective}
\label{sec:objective}

The anchor supervision sums a goal-feature loss and a feature-difference loss for the two heads of \cref{eq:heads}:
\begin{equation}
  \mathcal{L}_{\mathrm{anchor}}
  =\underbrace{\big\langle 1-\cos(\hat{z},z^\star)\big\rangle_w}_{\mathcal{L}_{\mathrm{goal}}}
  +\underbrace{\big\langle\|\hat{\delta}-\delta^\star\|_2^2\big\rangle}_{\mathcal{L}_{\mathrm{delta}}}.
  \label{eq:anchor-loss}
\end{equation}
$\mathcal{L}_{\mathrm{goal}}$ is the cosine error to the teacher features of the anchor frame, averaged over samples and grid cells with weights $w$ that are larger for cells whose appearance changes more; $\mathcal{L}_{\mathrm{delta}}$ is the squared error to the true change $z^\star-z$.
The overall training objective is
\begin{equation}
  \mathcal{L}=\mathcal{L}_{\mathrm{video}}+\mathcal{L}_{\mathrm{action}}
  +\lambda_{\mathrm{anchor}}\,\mathcal{L}_{\mathrm{anchor}},
  \label{eq:total-loss}
\end{equation}
where $\mathcal{L}_{\mathrm{video}}$ and $\mathcal{L}_{\mathrm{action}}$ are the flow-matching losses of \cref{eq:fm}, applied to the resampled future frames and the corresponding target actions, and $\lambda_{\mathrm{anchor}}$ weights the anchor supervision.

\section{Experiments}
\label{sec:exp}

\newcommand{\realrobotfigure}{%
\begin{figure*}[t]
  \centering
  \includegraphics[width=\linewidth]{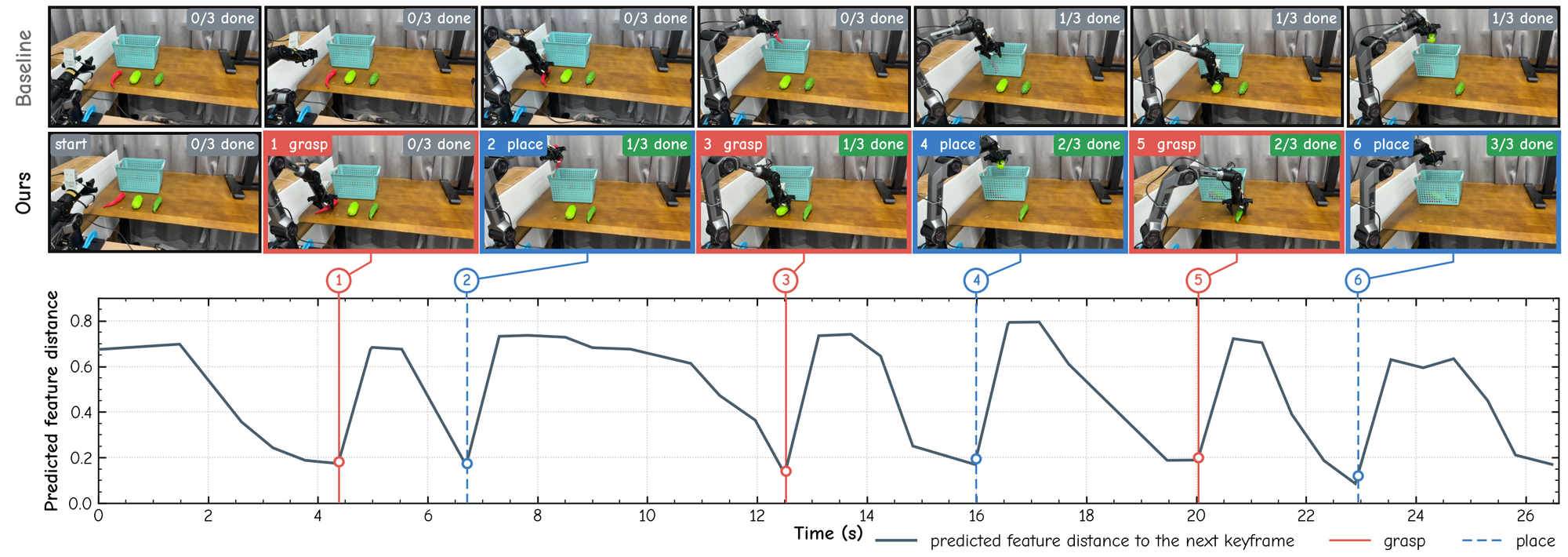}
  \caption{\textbf{Real-robot table tidying.}
  Top: Fast-WAM; middle: AnchorWAM at its key events (red: grasps; blue: releases), at the same moments.
  Bottom: the anchor-token feature distance to the next key frame decreases as each event approaches and jumps back once it is completed.
  AnchorWAM places all three objects in about 23\,s; Fast-WAM has placed one by then.}
  \label{fig:real}
\end{figure*}}
\newcommand{\realrobotfigureatpage}{\ifnum\value{page}<7 \afterpage{\realrobotfigureatpage}\else\realrobotfigure\fi}
\afterpage{\realrobotfigureatpage}

We evaluate AnchorWAM on LIBERO~\cite{liu2023libero}, LIBERO-Plus~\cite{fei2026libero}, and RoboCasa~\cite{nasiriany2024robocasa}, using Fast-WAM~\cite{yuan2026fast} as both the backbone and the main baseline.
The policy trained on LIBERO is evaluated zero-shot on LIBERO-Plus, and a separate policy is trained and evaluated on RoboCasa.
On all benchmarks, AnchorWAM and Fast-WAM use the same replanning interval, and we compare their success rates, control steps, and model calls.
Our experiments answer four questions:
(1) Does AnchorWAM improve the success rate while reducing control steps? (\cref{sec:main-results})
(2) Which component accounts for each gain? (\cref{sec:ablation})
(3) Do the anchor tokens represent the upcoming key frame, and where are the steps saved? (\cref{sec:analysis})
(4) Do these effects carry over to a real robot? (\cref{sec:real})

\subsection{Main Results}
\label{sec:main-results}

\begin{table}[t]
  \centering
  \small
  \caption{\textbf{Success rates (\%) on LIBERO, LIBERO-Plus, and RoboCasa Kitchen24.}
  Fast-WAM and AnchorWAM are evaluated under the same pipeline; other results are taken from published sources with different training data and settings and serve only as a reference.
  $^\ast$: reproduced by Pri4R~\cite{kim2026pri4r}; $^\dagger$: evaluated by us; $^\ddagger$: reported by ZimaBlue~\cite{wu2026zimablue}. GR00T-N1 and GR00T-N1.5 LIBERO results are from~\cite{koo2026hamlet} and~\cite{kim2026rldx}, respectively.
  Sources and protocol differences are detailed in the supplementary material.}
  \label{tab:libero}
  \setlength{\tabcolsep}{4pt}
  \resizebox{\linewidth}{!}{%
  \begin{tabular}{lccccc}
    \toprule
    \multicolumn{1}{c}{\multirow{2}{*}{Method}} & \multicolumn{2}{c}{LIBERO} & \multicolumn{2}{c}{LIBERO-Plus} & RoboCasa \\
    \cmidrule(lr){2-3} \cmidrule(lr){4-5}
    & Avg. & Long & Avg. & Long & Kitchen24 \\
    \midrule
    OpenVLA-OFT~\cite{kim2025fine} & 97.1 & 94.5 & 69.6 & -- & 33.1$^\ast$ \\
    $\pi_0$~\cite{black2024pi_0} & 94.2 & 85.2 & 53.6 & -- & 62.5 \\
    GR00T-N1~\cite{bjorck2025gr00t} & 94.3 & 89.6 & -- & -- & 49.6 \\
    GR00T-N1.5 & 86.5 & 76.0 & 66.3 & -- & 64.1 \\
    \midrule
    LingBot-VA~\cite{li2026causal} & 98.5 & 96.4$^\dagger$ & 69.5$^\ddagger$ & -- & -- \\
    \midrule
    Fast-WAM$^\dagger$~\cite{yuan2026fast} & 97.20 & 95.20 & 70.04 & 59.83 & 71.50 \\
    AnchorWAM (Ours) & 97.80 & 96.60 & 80.41 & 76.18 & 79.75 \\
    \bottomrule
  \end{tabular}}
\end{table}
\begin{table}[t]
  \centering
  \small
  \caption{\textbf{Execution efficiency.}
  Control steps and model calls per episode, averaged over all episodes; the last row gives the relative change of AnchorWAM with respect to Fast-WAM.
  Fast-WAM and AnchorWAM execute 10 steps per call on LIBERO-Plus and 16 on RoboCasa.}
  \label{tab:efficiency}
  \setlength{\tabcolsep}{4pt}
  \begin{adjustbox}{max width=\linewidth}
  \begin{tabular}{l|cc|cc}
    \hline
    \multicolumn{1}{c|}{\multirow{2}{*}{Method}} & \multicolumn{2}{c|}{LIBERO-Plus} & \multicolumn{2}{c}{RoboCasa} \\
    \cline{2-5}
    & Steps $\downarrow$ & Calls $\downarrow$ & Steps $\downarrow$ & Calls $\downarrow$ \\
    \hline
    Fast-WAM & 262.1 & 26.51 & 355.3 & 22.73 \\
    AnchorWAM (Ours) & \textbf{191.1} & \textbf{19.47} & \textbf{252.9} & \textbf{16.31} \\
    \quad \vs Fast-WAM & $-$27.1\% & $-$26.5\% & $-$28.8\% & $-$28.2\% \\
    \hline
  \end{tabular}
  \end{adjustbox}
\end{table}

\begin{figure*}[t]
  \centering
  \includegraphics[width=\linewidth]{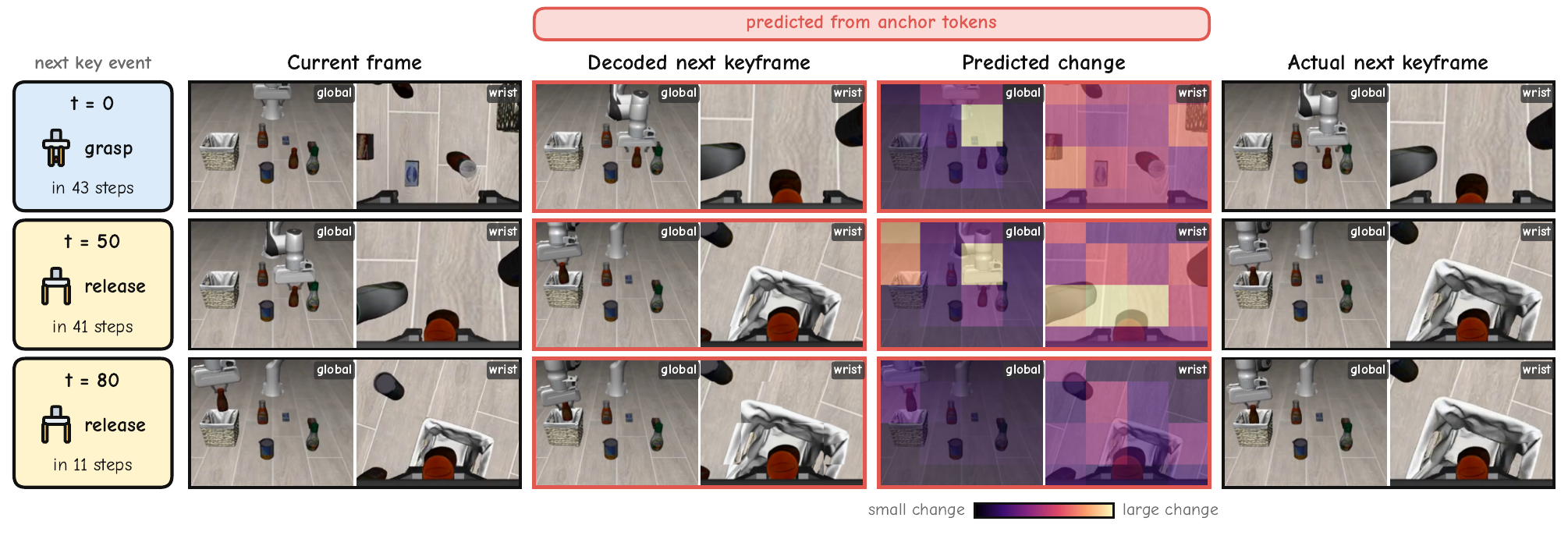}
  \caption{\textbf{Key frames predicted by the anchor tokens.}
  Each row is one step of a closed-loop LIBERO episode.
  Columns: the current frame (global and wrist views); the key frame decoded from the anchor tokens by nearest-neighbor retrieval of training features; the predicted change (difference between predicted and current features); and the actual next key frame.}
  \label{fig:anchor-vis}
\end{figure*}

\paragraph{Success rate.}
On LIBERO, the baseline uses the official Fast-WAM weights; on RoboCasa, we train a separate policy on the 24 atomic tasks with 300 MimicGen~\cite{mandlekar2023mimicgen} demonstrations per task and reproduce Fast-WAM under the same protocol.
As shown in \cref{tab:libero}, AnchorWAM achieves a higher success rate than Fast-WAM on all three benchmarks.
The gain is small on standard LIBERO (97.80\% \vs 97.20\%), which is close to saturation, and larger in harder settings: 10.37 percentage points under the distribution shifts of LIBERO-Plus and 8.25 points in the more diverse scenes of RoboCasa. It is largest, 16.35 points, on the LIBERO-Plus Long tasks, which contain several grasps and placements.
At the same time, AnchorWAM uses fewer control steps, so the acceleration does not come at the cost of success.
Per-suite and per-category results, training configurations, and evaluation protocols are given in the supplementary material.

\paragraph{Efficiency.}
Both methods use the same replanning interval, so fewer model calls follow directly from fewer control steps.
As shown in \cref{tab:efficiency}, over all episodes AnchorWAM reduces control steps and model calls by 27.1\% and 26.5\% on LIBERO-Plus and by 28.8\% and 28.2\% on RoboCasa.
When only successful episodes are counted, model calls decrease by 23.7\%, 25.4\%, and 35.3\% on LIBERO, LIBERO-Plus, and RoboCasa, respectively.
On the episodes solved by both methods, control steps and model calls decrease by 24.4\% and 23.5\% on LIBERO and by 38.9\% and 37.9\% on RoboCasa, so the gain does not come from differences in which episodes succeed.

\subsection{Ablation Studies}
\label{sec:ablation}

\begin{table}[t]
  \centering
  \small
  \caption{\textbf{Ablation on LIBERO-Plus and RoboCasa.}
  Anchor tokens and anchor-aware acceleration both raise the success rate, and combining them is best; uniform 2$\times$ acceleration saves the most steps but lowers the success rate, even with anchor tokens.
  Anchor-aware acceleration includes the local speed term; steps are averaged over successful episodes.}
  \label{tab:ablation}
  \setlength{\tabcolsep}{3pt}
  \begin{tabular}{cc|cc|cc}
    \toprule
    \multirow{2}{*}{Acceleration} & \multirow{2}{*}{\shortstack{Anchor\\tokens}} & \multicolumn{2}{c|}{LIBERO-Plus} & \multicolumn{2}{c}{RoboCasa} \\
    & & SR $\uparrow$ & Steps $\downarrow$ & SR $\uparrow$ & Steps $\downarrow$ \\
    \midrule
    --                  & --         & 70.04 & 159.8 & 71.50 & 281.1 \\
    Uniform (2$\times$) & --         & 67.20 & 107.4 & 68.75 & 171.2 \\
    Uniform (2$\times$) & \checkmark & 68.13 & \textbf{105.9} & 69.83 & \textbf{168.6} \\
    Anchor-aware        & --         & 73.86 & 121.5 & 74.00 & 187.4 \\
    --                  & \checkmark & 74.84 & 159.2 & 76.75 & 282.0 \\
    \midrule
    Anchor-aware & w/o $\mathcal{L}_{\mathrm{goal}}$  & 77.08 & 118.4 & 76.50 & 180.2 \\
    Anchor-aware & w/o $\mathcal{L}_{\mathrm{delta}}$ & 78.86 & 117.6 & 78.33 & 178.7 \\
    \midrule
    Anchor-aware & \checkmark & \textbf{80.41} & 117.9 & \textbf{79.75} & 179.1 \\
    \bottomrule
  \end{tabular}
\end{table}

\paragraph{Component ablation.}
In \cref{tab:ablation}, we add the two components to Fast-WAM (first row).
Anchor tokens alone raise the success rate by 4.80 and 5.25 percentage points without changing the execution pace, and removing the goal-feature or the feature-difference loss from the full model lowers the success rate by about 3.3 and 1.5 points, respectively; predicting the next key frame thus leads to more accurate actions.
Where to accelerate matters: uniform acceleration saves the most steps but lowers the success rate below the baseline, consistent with \cref{fig:probe}, whereas anchor-aware acceleration still saves 24.0\% and 33.3\% of the steps and raises the success rate by 3.82 and 2.50 points.
We attribute this gain to the training targets, which the resampling makes key-event-centric: removing redundant targets only far from key events makes the fine motions around grasps and releases a larger share of the targets.
Anchor tokens add 6.55 and 5.75 points on top of anchor-aware acceleration but only about 1 point on top of uniform acceleration, so the predicted key frame helps most when the original pace is kept around key events.
The full model achieves the highest success rate with 26.2\% and 36.3\% fewer control steps than Fast-WAM.
The supplementary material examines whether the gain from anchor tokens comes from predicting the next key event rather than from generic auxiliary feature supervision, and analyzes the original-pace windows, the acceleration-rule replay, and the action representation.

\begin{figure}[t]
  \centering
  \includegraphics[width=\linewidth]{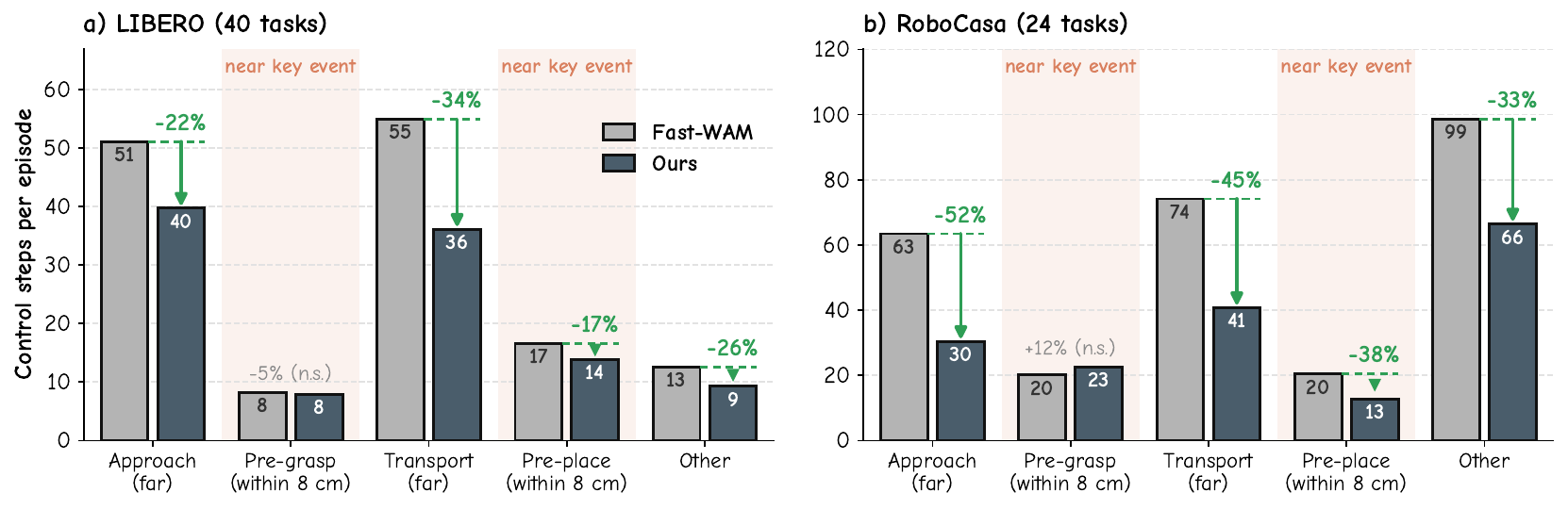}
  \caption{\textbf{Control steps per episode by phase} on (a) LIBERO and (b) RoboCasa.
  Phases within 8\,cm of a grasp or placement are shaded; n.s.: not significant.}
  \label{fig:phase}
\end{figure}

\subsection{Analysis}
\label{sec:analysis}

\paragraph{Do the anchor tokens represent the upcoming key frame?}
\Cref{fig:anchor-vis} visualizes the key frame predicted by the anchor tokens.
Even 43 control steps before a grasp, the decoded frame already shows the gripper enclosing the target object, nearly identical to the actual grasp; once the grasp is completed, the prediction immediately turns to the next release.
Over 800 closed-loop LIBERO episodes, from 10 to 49 control steps before a key event, the cosine similarity between the predicted features and those of the actual key frame stays at about 0.87, whereas that between the features of the current frame and those of the key frame drops from 0.77 to 0.59 with distance; 79.9\% of the retrieved key frames correspond exactly to the upcoming event.
The anchor tokens thus represent the next key frame rather than the current one.
They also encode how far away it is: the predicted change, \ie, the difference between the predicted and current features, gradually decreases as the key event approaches (see also \cref{fig:real}), and it concentrates where the scene will actually change.
Among the 16 cells of the global view, the cell with the largest predicted change coincides with that of the largest actual change in 66.0\% of the cases, compared with 33.2\% for a shuffled control and 6.25\% for random guessing.

\paragraph{Where are the steps saved?}
We split each episode into phases by whether the gripper is within 8\,cm of the next grasp or placement (\cref{fig:phase}).
The saved steps come mainly from phases far from key events: approach and transport steps decrease by 22\% and 34\% on LIBERO and by 52\% and 45\% on RoboCasa.
In contrast, the pre-grasp phase shows no significant change on either benchmark (8 \vs 8 and 20 \vs 23 steps).
Steps before a placement also decrease (17\% and 38\%), in line with the shorter original-pace windows used for releases.
The acceleration thus shortens the motions between key events while keeping the motions before a grasp at the original pace, consistent with the real-robot breakdown in \cref{sec:real}.

\paragraph{Why do success and efficiency improve together?}
The two gains come from different parts of a task.
Most saved steps lie far from key events, where success is insensitive to the pace (\cref{fig:probe,fig:phase}), while the motions before a grasp keep the original pace.
Success improves around key events for two reasons: the anchor tokens give the approaching motion an explicit goal, and the resampling makes the fine motions near key events a larger share of the training targets (\cref{tab:ablation}).
The two components are also complementary: their combined gain (10.37 and 8.25 points) exceeds the sum of their individual gains (8.62 and 7.75 points).

\subsection{Real-World Experiments}
\label{sec:real}

\begin{table}[t]
  \centering
  \small
  \caption{\textbf{Real-robot table tidying.}
  Completion time is split into grasping, placing, and the remaining motions, which are mainly transfers; the phases are defined in the supplementary material.
  Completion time and model calls are averaged over successful trials.}
  \label{tab:real}
  \begin{tabular}{l|cc}
    \hline
    \multicolumn{1}{c|}{Metric} & Fast-WAM & AnchorWAM (Ours) \\
    \hline
    Success rate $\uparrow$ & 75\% (15/20) & \textbf{90\%} (18/20) \\
    Model calls $\downarrow$ & 61 & \textbf{40} ($-$34.4\%) \\
    \hline
    \multicolumn{3}{l}{\textit{Completion time (s) $\downarrow$}} \\
    \quad Grasp & 3.0 & 3.1 \\
    \quad Place & 3.1 & 2.8 \\
    \quad Transfer & 34.0 & \textbf{20.4} ($-$40.0\%) \\
    \quad Total & 40.1 & \textbf{26.3} ($-$34.4\%) \\
    \hline
  \end{tabular}
\end{table}

We evaluate AnchorWAM on a table-tidying task with an AgileX PiPER 6-DoF robot arm: the robot picks up three objects one by one and places them into a basket, which involves six key events (three grasps and three releases) connected by transfer motions.
Each method is evaluated for 20 trials; details of the setup are given in the supplementary material.

As shown in \cref{fig:real}, the feature distance predicted by the anchor tokens decreases as each grasp or release approaches and jumps back once it is completed, so AnchorWAM keeps track of the next key event throughout the task.
Compared with Fast-WAM, AnchorWAM raises the success rate from 75\% to 90\% and shortens the completion time by 34.4\% (\cref{tab:real}).
The saved time comes almost entirely from the transfer motions, while the time spent on grasping and placing barely changes.
As in simulation, AnchorWAM raises the success rate, and the acceleration saves time mainly away from key events.

\section{Conclusion}
\label{sec:conclusion}

We presented AnchorWAM, a world action model that organizes both its goal and its pace around key events.
Anchor tokens predict the next key frame, giving the approaching motion an explicit goal.
An acceleration experiment shows that task success is most sensitive to the actions around key events such as grasps and releases; accordingly, anchor-aware progressive acceleration keeps the original pace there and takes longer strides elsewhere.
On LIBERO, LIBERO-Plus, RoboCasa, and a real robot, AnchorWAM improves the success rate while reducing control steps and model calls, without generating future frames at inference.
\textbf{Limitations.}
Key events are currently defined by gripper switches and contact onsets, with original-pace windows set by hand, and contact onsets are detected from simulator contact signals.
Key events without such signals, \eg, in obstacle avoidance, could be annotated manually or by a vision-language model, which we leave for future work.
The achievable acceleration is also bounded by the speed that the robot can physically track.

{
    \small
    \bibliographystyle{ieeenat_fullname}
    \bibliography{main}
}

\clearpage
\maketitlesupplementary
\appendix
\setcounter{table}{0}
\setcounter{figure}{0}
\renewcommand{\thetable}{S\arabic{table}}
\renewcommand{\thefigure}{S\arabic{figure}}

\section{Related Work}
\label{sec:related}

\paragraph{World action models.}
Vision-language-action models map observations and instructions directly to actions~\cite{kim2024openvla,kim2025fine,black2024pi_0,intelligence2025pi05,bjorck2025gr00t}, typically as action chunks~\cite{zhao2023learning,chi2025diffusion}.
Another line of work brings video prediction into control, either by generating future videos or subgoal images for a low-level controller to follow~\cite{du2023learning,black2024zero}, or by pretraining policies with video prediction~\cite{wu2024unleashing,hu2024video}.
Recent world action models (WAMs) couple a pretrained video generation backbone such as Wan~\cite{wan2025wan} with action generation and learn future frames and actions jointly~\cite{zhu2025unified,li2026causal,ye2026world,bi2026motus,shen2026videovla,kim2026cosmos,wu2026zimablue,gong2026rethinking}; we refer to~\cite{lu2026world} for a survey.
Related models also combine future prediction or world modeling with action learning~\cite{yan2026robust,zheng2025flare,tian2025predictive,zhang2026dreamvla,feng2025vidar,feng2025vidarc,cen2025worldvla,wang2026unified,huang2026enerverse,ren2025videoworld}.
Fast-WAM~\cite{yuan2026fast}, on which we build, keeps future-frame supervision during training but does not generate future frames at inference, and latent world models such as V-JEPA~2~\cite{assran2025v} predict in feature space rather than in pixels.
WALL-WM~\cite{li2026wall} also relates world action modeling to events.
These models imagine the future at the fixed temporal scale of the demonstrations.
AnchorWAM instead first predicts the next key frame and conditions both the subsequent imagination and the actions on it.

\paragraph{Faster-than-demonstration execution.}
Several methods let a policy execute faster than its demonstrations by deciding where the demonstrations can be accelerated.
DemoSpeedup~\cite{guo2025demospeedup} uses the action entropy, SAIL~\cite{arachchige2025sail} and SkiP~\cite{dai2026skip} use the motion complexity, with SkiP keeping fine-grained execution in key segments such as those around gripper events, and PaceVLA~\cite{jeon2026pacevla} trains a module that switches among several temporal granularities.
B-spline Policy~\cite{han2026b} and SplineWAM~\cite{guo2026splinewam} represent actions with B-splines, the latter adapting the action horizon to the fitting error.
These methods use the statistics of the actions themselves to decide where to accelerate.
AnchorWAM uses the upcoming key event to decide where to accelerate and, through the predicted key frame, also tells the policy which state to reach.

\paragraph{Adaptive execution and efficient inference.}
A complementary direction adapts, at inference time, how much of a predicted action chunk is executed before replanning~\cite{wang2026trust,ye2026rethink,liang2026adaptive,cai2026aha}.
Other efforts reduce the cost of each model call, \eg, with fewer sampling steps~\cite{prasad2024consistency}, caching~\cite{xu2026vla,zhao2026c}, compact action tokenization~\cite{pertsch2025fast}, or system-level acceleration~\cite{zuo2026mars}, or hide the inference latency through asynchronous real-time execution~\cite{black2026real,tang2025vlash}.
AnchorWAM is orthogonal to these: it keeps the replanning interval fixed and reduces the number of control steps needed to complete a task.

\paragraph{Key frames, waypoints, and goal prediction.}
Key frames and waypoints have long been used to abstract manipulation trajectories: PerAct~\cite{shridhar2023perceiver} predicts keyframe actions, ChainedDiffuser~\cite{xian2023chaineddiffuser} combines keypose prediction with trajectory diffusion, AWE~\cite{shi2023waypoint} extracts waypoints from demonstrations, and Chain-of-Action~\cite{zhang2026chain} models trajectories autoregressively.
Subgoal-image methods first generate a goal image and then reach it~\cite{black2024zero,du2023learning}, and goal-conditioned visual representations such as VIP~\cite{ma2022vip} and LIV~\cite{ma2023liv} measure progress toward a goal in feature space.
AnchorWAM differs in that it predicts the DINOv3~\cite{simeoni2025dinov3} features of the next key frame inside the WAM, uses them to condition both the imagination and the actions, and requires neither image generation nor a teacher encoder at inference.

\paragraph{Building blocks.}
Both experts are trained with flow matching~\cite{lipman2022flow}, rotations in our actions use the continuous 6D representation~\cite{zhou2019continuity}, and our simulation benchmarks LIBERO~\cite{liu2023libero} and RoboCasa~\cite{nasiriany2024robocasa} are built on robosuite~\cite{zhu2020robosuite} and MuJoCo~\cite{todorov2012mujoco}.

\section{Implementation Details}
\label{sec:supp-impl}

\subsection{Hyperparameters}
\label{sec:supp-hparams}

\Cref{tab:supp-hparams} lists all hyperparameters.
Window lengths and strides are measured in demonstration frames; \cref{sec:supp-replay} explains how the original-pace windows and the stride bound were chosen.
AnchorWAM and Fast-WAM are initialized from the same Wan2.2-TI2V-5B video backbone~\cite{wan2025wan} and the same pretrained action expert.

\begin{table}[t]
  \centering
  \footnotesize
  \caption{\textbf{Hyperparameters.} The LIBERO column also applies to LIBERO-Plus; training on RoboCasa lasts 4 epochs; the learning rate decays to $10^{-6}$. Windows and strides are in demonstration frames.}
  \label{tab:supp-hparams}
  \setlength{\tabcolsep}{3pt}
  \begin{adjustbox}{max width=\linewidth}
  \begin{tabular}{lcc}
    \toprule
    Parameter & LIBERO & RoboCasa \\
    \midrule
    \multicolumn{3}{l}{\textit{Anchor-aware acceleration}} \\
    Grasp/contact window $R_1$ / $G$ & 24 / 12 & 24 / 12 \\
    Release window $R_1$ / $G$ & 8 / 4 & 8 / 4 \\
    Stride growth scale $R_0$ & 20 & 20 \\
    Base stride bound $S_{\max}$ & 3 & 3 \\
    Threshold $J$ (stride $\times0.8$) & 3\,cm & 3\,cm \\
    Gripper debounce (minimum hold) & 3 & 3 \\
    \midrule
    \multicolumn{3}{l}{\textit{Local speed term}} \\
    Speed smoothing / $W_v$ & 5 / 25 & 5 / 25 \\
    $\gamma$ / $C_{\max}$ / $S'_{\max}$ & 2 / 2 / 5 & 2 / 2 / 5 \\
    \midrule
    \multicolumn{3}{l}{\textit{Anchor tokens}} \\
    Teacher encoder & \multicolumn{2}{c}{DINOv3 ViT-B/16} \\
    Views $\times$ grid & $2\times(4\times4)$ & $3\times(4\times4)$ \\
    Number of anchor tokens $P$ & 32 & 48 \\
    Descriptor dim.\ (PCA, $L_2$-norm.) & 256 & 256 \\
    $\lambda_{\mathrm{anchor}}$ / weight of $\mathcal{L}_{\mathrm{delta}}$ & 0.1 / 1.0 & 0.1 / 1.0 \\
    \midrule
    \multicolumn{3}{l}{\textit{Policy and training}} \\
    Chunk length $H$ / executed steps $k$ & 32 / 10 & 32 / 16 \\
    Action / state dim. & 10 / 20 & 10 / 20 \\
    Video frames per sample & 9 & 9 \\
    Image size (views side by side) & $224\times448$ & $224\times672$ \\
    Optimizer & \multicolumn{2}{c}{AdamW, $\beta{=}(0.9,0.95)$, wd 0.01} \\
    Learning rate & \multicolumn{2}{c}{$10^{-4}$, cosine, 5\% warm-up} \\
    GPUs $\times$ batch $\times$ accum. & $8\times16\times1$ & $8\times8\times4$ \\
    Training steps & 20,410 & 32,400 \\
    Precision / gradient clipping & bf16 / 1.0 & bf16 / 1.0 \\
    Denoising steps at inference & 10 & 10 \\
    \bottomrule
  \end{tabular}
  \end{adjustbox}
\end{table}

\subsection{Action Encoding}
\label{sec:supp-action}

Acceleration makes adjacent control targets much farther apart.
If actions were encoded as increments with respect to the measured end-effector pose (the target minus the measured pose, divided by a fixed scale and clipped), a considerable fraction of the accelerated actions would be clipped, losing information about the distance to the target;
in addition, acceleration increases the tracking lag of the controller, and re-referencing every chunk to the measured pose would discard this lag at every replanning.
We therefore encode all targets of a chunk relative to a chunk reference pose $(p_{\mathrm{ref}},R_{\mathrm{ref}})$:
\begin{equation}
  a_{t,j}=\big[\,p_{i_j}-p_{\mathrm{ref}},\ \rho_6\big(R_{\mathrm{ref}}^{\top}R_{i_j}\big),\ g_{i_j}\big],
  \label{eq:supp-action}
\end{equation}
where $\rho_6$ takes the first two columns of a rotation matrix and $g$ is the gripper command, giving 10 dimensions.
During training, the reference is the target sent at the previous demonstration step (the measured pose at the first frame of an episode);
at inference, it is the target last sent to the controller (in simulation, the $k$-th target of the previous chunk; see \cref{sec:supp-real} for the real robot), and each predicted action is decoded into an absolute target pose.
The tracking lag between the reference and the measured end-effector pose (3D translation and 6D rotation) is added to the robot state, together with the end-effector position (3), its 6D orientation (6), and the two finger positions (2), giving 20 dimensions.
Translations are scaled to $[-1,1]$ by their minimum and maximum; 6D rotations are not scaled.
On RoboCasa, all poses of an episode are expressed in the mobile-base frame of its first step.
The Fast-WAM baseline that we train on RoboCasa uses the same action encoding as AnchorWAM; on LIBERO and LIBERO-Plus, Fast-WAM uses the officially released weights with their original action representation.

\subsection{Uniform Acceleration in the Ablation}
\label{sec:supp-uniform}

The uniform 2$\times$ variant in \cref{tab:ablation} uses a nominal stride of 2 along the entire demonstration and does not keep the original pace around key events.
For executability, it follows the translation rule of \cref{sec:compression}, shortening the stride whenever the translation between adjacent targets exceeds a threshold, here 2\,cm, which is stricter than the $J=3$\,cm of AnchorWAM;
in addition, its sampled positions never skip a gripper switch, so that no gripper command is lost.
The stricter threshold shortens the uniform strides in fast motions, which tends to improve the success rate of the uniform variant;
even so, uniform acceleration remains below the unaccelerated baseline (\cref{tab:ablation}).

\section{Evaluation Protocol and Sources of Table~\ref{tab:libero}}
\label{sec:supp-protocol}

\paragraph{Sources.}
Except for Fast-WAM and AnchorWAM, the results in \cref{tab:libero} are taken from published papers or third-party reproductions whose training data, checkpoints, and inference settings differ; they serve only as a reference, and we do not mark the best result across sources.
$^\ast$ denotes the reproduction by Pri4R~\cite{kim2026pri4r};
$^\dagger$ denotes our evaluation, which covers the Fast-WAM row and LingBot-VA on LIBERO-Long;
$^\ddagger$ denotes the result reported by ZimaBlue~\cite{wu2026zimablue};
``--'' means that we found no verifiable public result under the corresponding protocol, not a success rate of zero.
\Cref{tab:supp-sources} lists the source of every external number.
We re-evaluated LingBot-VA on LIBERO-Long with its officially released weights on the same episodes as in \cref{tab:supp-protocol} (50 initial states per task), keeping its official inference settings such as the number of steps executed per call, and obtained 96.4\%; its paper reports 98.5\%.
The LIBERO average of this row is taken from the original paper.
For GR00T-N1.5 on LIBERO, results differ considerably across sources: we list 86.5\% and 76.0\% from RLDX-1~\cite{kim2026rldx}, whereas the reproduction in HAMLET~\cite{koo2026hamlet} reports 95.6\% and 87.8\%.

\begin{table*}[t]
  \centering
  \small
  \caption{\textbf{Sources of the external results in \cref{tab:libero}.}}
  \label{tab:supp-sources}
  \begin{tabular}{llp{0.58\linewidth}}
    \toprule
    Method & Result & Source and setting \\
    \midrule
    OpenVLA-OFT & LIBERO 97.1 / 94.5 & OpenVLA-OFT~\cite{kim2025fine}, Tab.~I (final version) \\
    OpenVLA-OFT & LIBERO-Plus 69.6 & LIBERO-Plus~\cite{fei2026libero}, Tab.~2 \\
    OpenVLA-OFT & RoboCasa 33.1$^\ast$ & Reproduced by Pri4R~\cite{kim2026pri4r}, Tab.~II, with 50 human demonstrations per task (Human-50), unlike our 300 MimicGen demonstrations per task \\
    $\pi_0$ & LIBERO 94.2 / 85.2 & Fine-tuned $\pi_0$ listed in OpenVLA-OFT~\cite{kim2025fine}, Tab.~I \\
    $\pi_0$ & LIBERO-Plus 53.6 & LIBERO-Plus~\cite{fei2026libero}, Tab.~2 \\
    $\pi_0$ & RoboCasa 62.5 & RLDX-1~\cite{kim2026rldx}, Tab.~1 (fine-tuned by its authors) \\
    GR00T-N1 & LIBERO 94.3 / 89.6 & HAMLET~\cite{koo2026hamlet}, Tab.~2 (reproduced by its authors) \\
    GR00T-N1 & RoboCasa 49.6 & GR00T N1~\cite{bjorck2025gr00t}, Tab.~4, 300 demonstrations per task \\
    GR00T-N1.5 & LIBERO 86.5 / 76.0 & RLDX-1~\cite{kim2026rldx}, Tab.~1 \\
    GR00T-N1.5 & LIBERO-Plus 66.3 & RLDX-1~\cite{kim2026rldx}, Tab.~1 \\
    GR00T-N1.5 & RoboCasa 64.1 & HAMLET~\cite{koo2026hamlet}, Tab.~2, 300 demonstrations per task \\
    LingBot-VA & LIBERO 98.5 & LingBot-VA~\cite{li2026causal} \\
    LingBot-VA & LIBERO-Plus 69.5$^\ddagger$ & ZimaBlue~\cite{wu2026zimablue}, Tab.~5 (zero-shot transfer); an unweighted mean over the seven perturbation categories, whereas we weight by the number of tasks \\
    \bottomrule
  \end{tabular}
\end{table*}

\paragraph{Training budget.}
On LIBERO and LIBERO-Plus, Fast-WAM uses the officially released LIBERO weights, and AnchorWAM is trained for 20,410 steps from the same video backbone and pretrained action expert.
On RoboCasa, we train Fast-WAM and AnchorWAM on the same data with the same base training configuration, both for 32,400 steps.
On the real robot, both methods also use the same training budget (\cref{sec:supp-real}).

\paragraph{Unified evaluation.}
Fast-WAM and AnchorWAM use the same evaluation code, initial states, and random seeds (\cref{tab:supp-protocol}).
The LIBERO success rate is the mean over the four suites; LIBERO-Plus is aggregated over all tasks, with the Long tasks forming a subset; RoboCasa is aggregated over all episodes.
Each episode starts with settling steps (30 on LIBERO and LIBERO-Plus, 10 on RoboCasa) that are neither counted as control steps nor charged to the step limit.
The task is checked after every step, and the episode ends as soon as it succeeds; otherwise, it runs until the step limit (\cref{tab:supp-protocol}) and counts as a failure.
Control steps count only the steps executed by the policy.

\begin{table}[t]
  \centering
  \footnotesize
  \caption{\textbf{Evaluation protocol of Fast-WAM and AnchorWAM.} Step limits are in control steps. $^\ast$Spatial, Object, and Goal / Long. $^\dagger$Official horizon of each task.}
  \label{tab:supp-protocol}
  \setlength{\tabcolsep}{2.5pt}
  \begin{adjustbox}{max width=\linewidth}
  \begin{tabular}{l|ccc}
    \toprule
    & LIBERO & LIBERO-Plus & RoboCasa \\
    \midrule
    Episodes & $4\times10\times50$ & $10{,}030\times1$ & $24\times50$ \\
    Initial states & 50 fixed/task & seed 1 & by episode \\
    Long subset & 500 & 2,519 & -- \\
    Steps per call & 10 & 10 & 16 \\
    Settling steps & 30 & 30 & 10 \\
    Step limit & 400 / 700$^\ast$ & 400 / 700$^\ast$ & 300--1000$^\dagger$ \\
    Fast-WAM weights & official & official & trained by us \\
    \bottomrule
  \end{tabular}
  \end{adjustbox}
\end{table}

\paragraph{Instructions on LIBERO-Plus.}
When generating instructions for non-language perturbation tasks, the upstream LIBERO-Plus code appends the perturbation indices to each instruction, \eg, \texttt{put the cream cheese in the bowl view 307 15 100 0 0 initstate 0}.
For these tasks, we remove the appended indices and recover the instruction from the base task name using the original LIBERO rule; language-perturbation tasks keep their rewritten instructions.
After this fix, the instructions of all 8,493 non-language tasks match the original LIBERO instructions in the training data word for word, and the 1,537 language tasks are unchanged.
The fix is applied to both Fast-WAM and AnchorWAM.
The LIBERO-Plus averages are computed by pooling all tasks (\eg, 7,025\,/\,10,030 = 70.04\% for Fast-WAM) rather than by averaging the four suite means.

\paragraph{Averaging scopes of the efficiency metrics.}
In \cref{tab:efficiency}, control steps and model calls are averaged over all episodes, both successful and failed; in \cref{tab:ablation}, steps are averaged over successful episodes only.
The full model therefore has different step counts in the two tables, 191.1 \vs 117.9 on LIBERO-Plus and 252.9 \vs 179.1 on RoboCasa, because the sets of episodes differ.
The reductions of 23.7\%--35.3\% in the abstract and the introduction refer to model calls per successful episode.
Relative reductions are always computed against Fast-WAM under the same scope, as $1-\text{ours}/\text{baseline}$, and success rates always use all episodes as the denominator.

\section{Per-Suite and Per-Category Results}
\label{sec:supp-breakdown}

\begin{figure*}[t]
  \centering
  \includegraphics[width=\linewidth]{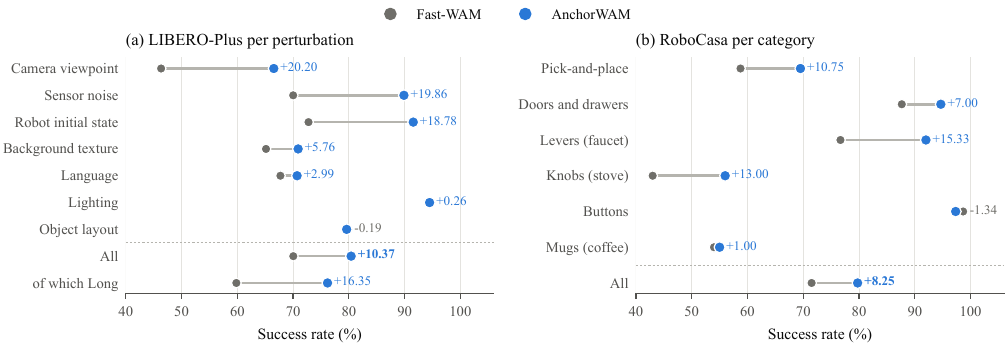}
  \caption{\textbf{Success rate (\%) per category}, Fast-WAM (gray) $\rightarrow$ AnchorWAM (blue), with the change in points.
  (a) LIBERO-Plus per perturbation category, each task evaluated once; the categories contain 1,599 (camera viewpoint), 1,601 (sensor noise), 1,550 (robot initial state), 1,076 (background texture), 1,537 (language), 1,142 (lighting), and 1,525 (object layout) tasks, 10,030 in total, of which 2,519 are Long tasks.
  (b) RoboCasa per category, 50 episodes per task; the categories contain 8, 6, 3, 2, 3, and 2 tasks, 24 in total.}
  \label{fig:supp-per-category}
\end{figure*}

\Cref{tab:supp-libero} and \cref{fig:supp-per-category} break down the success rates of Fast-WAM and AnchorWAM.
On LIBERO, AnchorWAM is higher on Spatial, Goal, and Long and 1.0 point lower on Object.
On LIBERO-Plus, the gains come mainly from camera-viewpoint, sensor-noise, and robot-initial-state perturbations (20.20, 19.86, and 18.78 points); the two methods are close under lighting changes, and AnchorWAM is slightly lower under layout changes.
The overall success rate is weighted by the number of tasks, and the Long tasks are listed separately rather than counted twice.
On RoboCasa, we group the 24 tasks into six categories for analysis; this grouping is ours, not an official one.
AnchorWAM is higher in five of them and slightly lower on buttons; the overall rate is weighted by the number of tasks.
The categories contain:
pick-and-place: PnPCounterToCab, PnPCabToCounter, PnPCounterToSink, PnPSinkToCounter, PnPCounterToMicrowave, PnPMicrowaveToCounter, PnPCounterToStove, PnPStoveToCounter;
doors and drawers: Open/CloseDoubleDoor, Open/CloseSingleDoor, Open/CloseDrawer;
levers: TurnOnSinkFaucet, TurnOffSinkFaucet, TurnSinkSpout;
knobs: TurnOnStove, TurnOffStove;
buttons: CoffeePressButton, TurnOnMicrowave, TurnOffMicrowave;
mugs: CoffeeSetupMug, CoffeeServeMug.

\begin{table}[t]
  \centering
  \small
  \caption{\textbf{LIBERO success rate (\%) per suite} (500 episodes each).}
  \label{tab:supp-libero}
  \begin{adjustbox}{max width=\linewidth}
  \begin{tabular}{l|cccc|c}
    \toprule
    & Spatial & Object & Goal & Long & Avg. \\
    \midrule
    Fast-WAM & 97.4 & 99.8 & 96.4 & 95.2 & 97.20 \\
    AnchorWAM & 97.6 & 98.8 & 98.2 & 96.6 & 97.80 \\
    \bottomrule
  \end{tabular}
  \end{adjustbox}
\end{table}

\section{Efficiency}
\label{sec:supp-efficiency}

\subsection{Three Averaging Scopes}
\label{sec:supp-scopes}

The main paper reports efficiency over all episodes, over the successful episodes of each method, and over the episodes solved by both methods.
\Cref{tab:supp-scopes} collects the relative changes of AnchorWAM with respect to Fast-WAM under the three scopes.
On LIBERO, successful episodes with Fast-WAM and AnchorWAM take 142.9 \vs 107.8 control steps and 14.73 \vs 11.24 model calls on average.
The successful episodes take 16.42 \vs 12.24 calls on LIBERO-Plus and 18.04 \vs 11.66 on RoboCasa.
Model calls are counted as $\lceil\text{steps}/10\rceil$ per episode on LIBERO and LIBERO-Plus, and taken from the inference logs on RoboCasa.
Percentages are computed from the raw data and may differ by 0.1 percentage points from those recomputed with rounded means (\eg, $1-11.66/18.04=35.4\%$, but 35.3\% from the raw data).
\Cref{tab:efficiency} does not include LIBERO, so we do not report the all-episode scope for it.

\begin{table}[t]
  \centering
  \footnotesize
  \caption{\textbf{Relative change (\%) in control steps and model calls} of AnchorWAM with respect to Fast-WAM under three averaging scopes.}
  \label{tab:supp-scopes}
  \setlength{\tabcolsep}{2.5pt}
  \begin{adjustbox}{max width=\linewidth}
  \begin{tabular}{l|cc|cc|cc}
    \toprule
    \multirow{2}{*}{Episodes} & \multicolumn{2}{c|}{LIBERO} & \multicolumn{2}{c|}{LIBERO-Plus} & \multicolumn{2}{c}{RoboCasa} \\
    & Steps & Calls & Steps & Calls & Steps & Calls \\
    \midrule
    All (\cref{tab:efficiency}) & -- & -- & $-$27.1 & $-$26.5 & $-$28.8 & $-$28.2 \\
    Successful (\cref{tab:ablation}) & $-$24.5 & $-$23.7 & $-$26.2 & $-$25.4 & $-$36.3 & $-$35.3 \\
    Solved by both & $-$24.4 & $-$23.5 & $-$29.6 & $-$28.7 & $-$38.9 & $-$37.9 \\
    \bottomrule
  \end{tabular}
  \end{adjustbox}
\end{table}

\section{Setups of the Analysis Experiments}
\label{sec:supp-analysis}

\paragraph{Acceleration probe (\cref{fig:probe}).}
We use Fast-WAM with the official LIBERO weights, executing 10 steps per call, on the 40 tasks of the four LIBERO suites with 5 initial states per task (each with a different random seed).
We first run the 200 episodes normally and record the time of every call and of every gripper switch.
We then branch at the $j$-th call ($j=0,\dots,11$): one branch accelerates only this execution by 3$\times$ (covering 30 steps of motion with 10 control steps), and the other keeps the original pace; all other executions, the initial state, and the random seed are unchanged.
This gives 4,800 branched runs (2,400 pairs), or 5,000 runs including the normal ones.
Gripper switches are taken from the normal runs of Fast-WAM.
We exclude the pairs whose normal run ends before the $j$-th call (198 pairs) and those in which no gripper switch follows the branching point (626 pairs), leaving 1,576 pairs from 38 tasks; the two tasks without any gripper switch (opening the middle drawer and pushing the plate) yield no pair.
A pair \emph{contains a key event} if the branching point is less than 30 steps before the next gripper switch, \ie, the accelerated execution covers a grasp or a release (768 pairs). Otherwise, the pair contains no key event (808 pairs).
The excess failure rate is the success rate at the original pace minus that under acceleration; its 95\% confidence interval is obtained by resampling whole tasks 3,000 times.
It is +9.4 points [6.0, 12.9] with a key event and +1.7 points [$-$0.6, 4.6] without.

\paragraph{Steps per phase (\cref{fig:phase}).}
Phases are defined by the gripper command and the distance of the end effector to where the next event occurs.
The approach phase (gripper open, to be closed) is split into far and near at 8\,cm from the end-effector position at closing; the transport phase (gripper closed, to be opened) is split at 8\,cm from the position at opening; everything after the last opening is counted as ``other''.
The main evaluation does not log the end-effector position at every step, so \cref{fig:phase} uses a separate evaluation that logs the per-step state (end-effector position, gripper command, and object positions).
On LIBERO, it uses the first 20 initial states of each task (a subset of the 50 of the main evaluation), 800 episodes in total, of which 747 are solved by both methods; on RoboCasa, a separate logged evaluation gives 782 episodes solved by both.
The efficiency statistics of \cref{sec:supp-scopes} instead come from the main evaluation (2,000 LIBERO episodes).
Because the sets of episodes differ, the total reduction on LIBERO is $-$25.5\% in \cref{fig:phase} and $-$24.4\% in \cref{tab:supp-scopes}; they are not two measurements of the same quantity.
The 95\% intervals of the relative changes are obtained by resampling whole tasks 2,000 times, and intervals that include zero are marked as not significant.

\section{Original-Pace Windows and Stride Bound}
\label{sec:supp-replay}

\begin{figure*}[t]
  \centering
  \includegraphics[width=\linewidth]{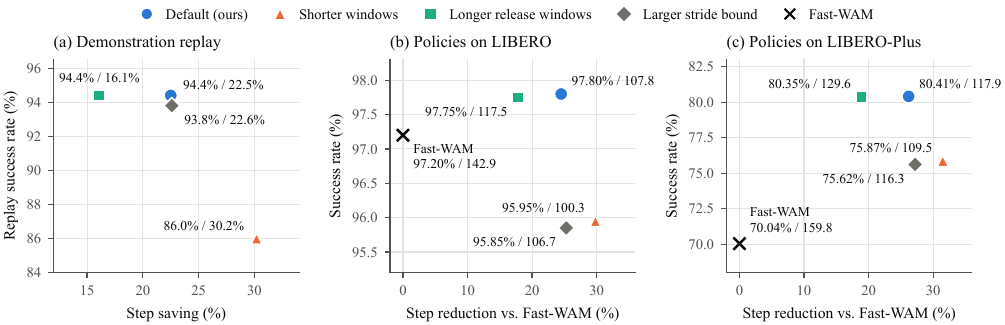}
  \caption{\textbf{Original-pace windows and stride bound.}
  (a) Replay of the 1,712 resampled LIBERO demonstrations; labels give the replay success rate / step saving.
  On the Long tasks, the replay success rates are 90.5\% (default), 85.8\% (shorter windows), 89.9\% (longer release windows), and 88.4\% (larger stride bound).
  The numbers of demonstrations succeeding only with the default configuration / only with the alternative are 174 / 30 for shorter windows, 17 / 17 for longer release windows, and 19 / 9 for a larger stride bound.
  (b, c) Policies trained with each configuration; labels give the success rate over all episodes / control steps averaged over the successful episodes of each variant, and the horizontal axis gives the reduction in these steps relative to Fast-WAM.}
  \label{fig:supp-window}
\end{figure*}

We choose the original-pace windows and the base stride bound in two steps: we first replay resampled demonstrations to test whether a configuration is executable (\cref{sec:supp-replay-setup,sec:supp-rules}), and then train policies with the same configurations (\cref{sec:supp-hparam-policy}).
Besides the default configuration (grasp windows 24/12, release windows 8/4, $S_{\max}=3$), we test three alternatives:
\emph{shorter windows} (grasp 12/6, release 4/2),
\emph{longer release windows}, as long as the grasp windows (24/12 for both),
and a \emph{larger stride bound} ($S_{\max}=4$).
All configurations use $R_0=20$, $J=3$\,cm, and the local speed term.

\subsection{Demonstration Replay}
\label{sec:supp-replay-setup}

We resample each LIBERO demonstration with a configuration, using the same code that produces the training labels.
Starting from the initial state of the demonstration, we execute the whole resampled trajectory in simulation in chunks of 10 targets, matching the 10 steps executed per model call on LIBERO; a final chunk with fewer than 10 targets is padded with the last frame of the demonstration, so the number of executed steps is always a multiple of 10.
A replay succeeds if the environment's success criterion is met.
We replay all 1,712 demonstrations of the four LIBERO suites.
The \emph{replay success rate} is the fraction of demonstrations that complete the task, and the \emph{step saving}, computed over successful replays, is $1-\sum\text{executed steps}/\sum\text{demonstration steps}$.
Replaying at the original pace succeeds in 97.0\% of the demonstrations.
Replay executes the demonstrated targets in open loop, without using new observations to correct deviations; it measures whether a resampled demonstration is executable, not an upper bound on the success rate of a closed-loop policy.

\subsection{Replay Results}
\label{sec:supp-rules}

\Cref{fig:supp-window}(a) compares the four configurations.
Shorter windows raise the step saving by 7.7 points but lower the replay success rate by 8.4 points; 174 demonstrations succeed only with the default configuration and 30 only with shorter windows.
Longer release windows do not raise the replay success rate (94.4\% for both, with 17 demonstrations succeeding only with the default configuration and another 17 only with longer release windows) but reduce the step saving by 6.4 points.
A larger stride bound adds only 0.1 points of step saving while lowering the overall and Long replay success rates by 0.6 and 2.1 points, respectively.
Because the windows before and after an event are changed together, these results cannot be attributed to either window separately, and $R_0$ is not varied.

\subsection{Policies Trained with Different Configurations}
\label{sec:supp-hparam-policy}

For \cref{fig:supp-window}(b, c), we train a policy with each configuration and evaluate it on LIBERO and LIBERO-Plus; apart from the windows and the stride bound, all variants share the training data, budget, and other settings of the default configuration.
Shorter windows reduce the control steps further but lower the success rate by 1.85 and 4.54 points on LIBERO and LIBERO-Plus.
Longer release windows change the success rate by only 0.05 and 0.06 points but increase the control steps.
A larger stride bound brings only a small additional step reduction and lowers the success rate by 1.95 and 4.79 points.
Taken together, the replay and policy results show that the default configuration gives the best balance between success and efficiency among the tested settings; we did not test these differences for statistical significance or equivalence.

\section{Choice of the Key Frames}
\label{sec:supp-keyframes}

\subsection{Definition and Detection}
\label{sec:supp-kf-detect}

Key frames (anchors) mark gripper switches and, where there is no gripper event, the onset of contact (\cref{tab:supp-kf-source}).
On LIBERO, contact onsets are used in three tasks (114 demonstrations): two of them contain no gripper switch (opening the middle drawer and pushing the plate), and in the third (opening the top drawer and putting the bowl inside), the contact onset marks the drawer opening, which precedes the grasp of the bowl.
We replay these demonstrations at the original pace and read the MuJoCo contact pairs at every step, keeping contacts between the robot and external objects and excluding self-contacts and contacts with the table, floor, and other world geometry.
Contact segments interrupted for at most 2 steps are merged, only segments lasting at least 3 steps are kept, and onsets within 10 steps of a gripper switch are discarded.
RoboCasa demonstrations do not contain the simulator state, so contacts cannot be read; we infer the onset of contact from the tracking efficiency, \ie, the projection of the actual displacement onto the commanded direction divided by the commanded displacement; the efficiency is about 0.25 in free motion.
A segment starts at a contact onset if the efficiency (smoothed over 5 frames) stays below 0.45 times the median free-motion efficiency of the episode for at least 5 frames while the commanded displacement exceeds 8\,mm.
Onsets within 10 frames after a gripper event are ignored, onsets less than 20 frames apart are merged, and at most 3 are kept per episode.
This rule is used only in episodes without a grasp, because pulling and carrying after a grasp, or retreating after a release, would be mistaken for contact.

\begin{table}[t]
  \centering
  \footnotesize
  \caption{\textbf{Sources of the key frames.}
  LIBERO uses contact onsets in 3 tasks (114 demonstrations). $^\ast$Only in episodes without a grasp. $^\dagger$Checked manually.}
  \label{tab:supp-kf-source}
  \setlength{\tabcolsep}{3pt}
  \begin{tabular}{l|lll}
    \toprule
    & Gripper events & Contact onsets & Fallback \\
    \midrule
    LIBERO & held $\ge3$ frames & MuJoCo contacts & -- \\
    RoboCasa & same & tracking eff.$^\ast$ & slowest frame \\
    Real robot & gripper signal$^\dagger$ & -- & -- \\
    \bottomrule
  \end{tabular}
\end{table}

\subsection{Rationale}
\label{sec:supp-kf-why}

Three observations support this choice.
First, the cost of acceleration is concentrated around these events (\cref{fig:probe}, \cref{sec:supp-analysis}): accelerating an execution raises the failure rate by 9.4 percentage points [6.0, 12.9] if it contains a grasp or a release, but by only 1.7 points [$-$0.6, 4.6] otherwise.
Second, the saved steps come from phases far from these events (\cref{fig:phase}), while the steps of the near pre-grasp phase do not change significantly (8.2 \vs 7.9 on LIBERO).
Third, the next event usually lies beyond the current action chunk: the next key frame is more than 32 frames (one chunk) away at 43.6\% of the LIBERO frames (median 28 frames) and at 69.9\% of the RoboCasa frames (median 59 frames), so the anchor provides a target that the current chunk does not cover.

\subsection{Comparison with VLM Key Frames}
\label{sec:supp-kf-vlm}

\begin{figure*}[t]
  \centering
  \includegraphics[width=\linewidth]{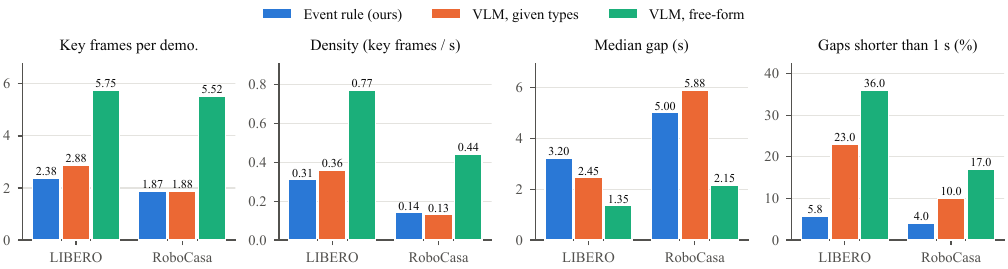}
  \caption{\textbf{Key-frame statistics per demonstration} on the full LIBERO and RoboCasa training sets: number of key frames, density in key frames per second, median gap between adjacent key frames, and share of gaps shorter than 1\,s.
  The median (range) of the number of key frames is 2 (1--7), 3 (1--7), and 6 (4--9) on LIBERO and 2 (0--6), 2 (1--7), and 6 (3--7) on RoboCasa for the event rule, VLM annotation with given event types, and free-form VLM annotation, respectively.}
  \label{fig:supp-kf-stats}
\end{figure*}

To test whether the event rule is a suitable source of key frames, we replace it with task-stage nodes annotated freely by a vision-language model (VLM) and change nothing else: the VLM key frames are used in the same way as ours, both for the acceleration and for the anchor supervision, and training and evaluation follow the AnchorWAM setup (\cref{tab:supp-kf-vlm}).
We annotate with \texttt{gpt-5.6-sol} in two stages.
In the coarse stage, the demonstration is sampled every 3 frames and arranged into contact sheets of 24 tiles, each labeled with its frame index, and the whole demonstration is sent together with the task instruction; the model returns frame windows that contain the key frames.
In the fine stage, each window is extended by 10 frames on both sides and shown frame by frame, and the model returns a single frame.
The model sees only the images and the instruction, not the gripper signal, the actions, or our annotations.
For \emph{free-form} annotation, the prompt asks for the moments that the model considers most important for understanding or executing the task and leaves the number and the kind of key frames to the model;
with \emph{given event types}, it defines grasp, release, and contact onsets and asks for the onset of every such event.
Free-form VLM key frames carry no event type, so all of them use the grasp windows (24/12); with given event types, each key frame uses the windows of its type, as in AnchorWAM.
The two sources reach similar success rates; the success rates with VLM key frames are higher by 0.21 and 0.25 points on LIBERO-Plus and RoboCasa, which we do not take as evidence of either a difference or an equivalence.
The event rule uses fewer key frames, and its successful episodes take 20.3\% and 14.5\% fewer control steps and 19.7\% and 14.0\% fewer model calls than those with VLM key frames.
The VLM nodes are denser, so the original-pace windows cover more of the demonstration and less of it can be accelerated.
\Cref{fig:supp-kf-stats} counts the key frames of each source on the full LIBERO and RoboCasa training sets, including VLM annotation with given event types.
Free-form VLM annotation produces more than twice as many key frames as the event rule, with shorter intervals between them: the median interval is 1.35\,s \vs 3.20\,s on LIBERO and 2.15\,s \vs 5.00\,s on RoboCasa, and 36\% and 17\% of its intervals are shorter than 1\,s.
With given event types, the VLM produces numbers of key frames close to those of the event rule.
These statistics describe how dense the annotation is, not how accurately events are localized.

\begin{figure*}[t]
  \centering
  \includegraphics[width=\linewidth]{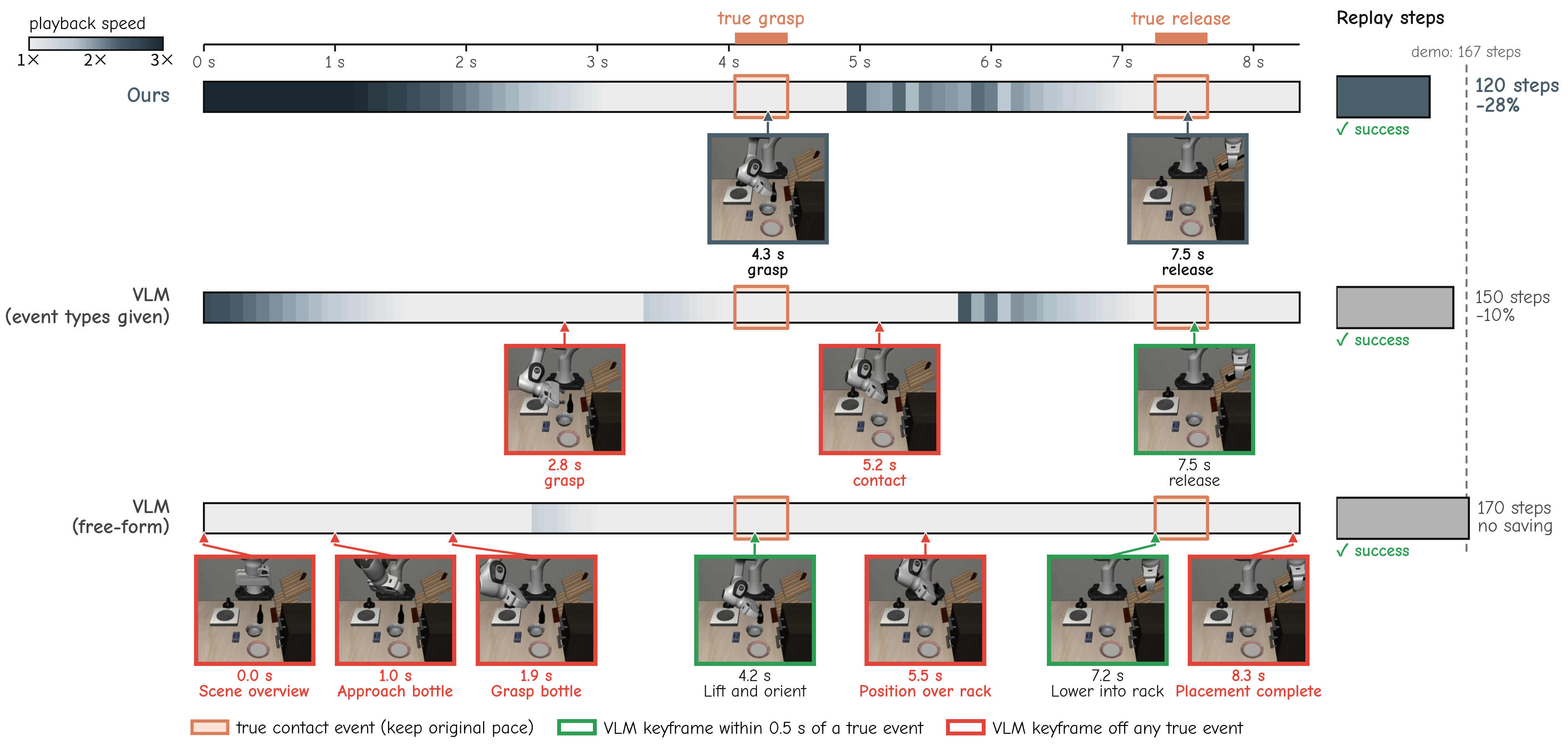}
  \caption{\textbf{Key frames and playback speed on one demonstration} (LIBERO-Goal, ``put the wine bottle on the rack'').
  Rows: our event rule, VLM key frames with given event types, and free-form VLM key frames; shading gives the playback speed (1$\times$--3$\times$), and orange boxes mark the true grasp and release.
  Green: a VLM key frame within 0.5\,s of a true event; red: away from any true event.
  The demonstration has 167 steps (8.3\,s); all three variants replay successfully, with 120, 150, and 170 executed steps, counted in chunks of 10 as in \cref{sec:supp-replay-setup}, so the free-form VLM key frames give no saving over the original pace (also 170 executed steps).
  The figure illustrates a single demonstration and is not a statistic of VLM localization errors.}
  \label{fig:supp-kf-case}
\end{figure*}

\Cref{fig:supp-kf-case} illustrates this on one demonstration: the semantic stages selected by the VLM are not necessarily aligned with the interactions that require fine control, and the denser nodes leave less room for acceleration.

\begin{table}[t]
  \centering
  \footnotesize
  \caption{\textbf{Event rule \vs VLM key frames.}
  Success rates use all episodes; steps and calls are averaged over the successful episodes of each variant, with the change relative to Fast-WAM under the same scope in parentheses (Fast-WAM: 159.8 steps / 16.42 calls on LIBERO-Plus, 281.1 / 18.04 on RoboCasa).
  Key frames per demonstration are counted on the full training sets.}
  \label{tab:supp-kf-vlm}
  \setlength{\tabcolsep}{2pt}
  \begin{adjustbox}{max width=\linewidth}
  \begin{tabular}{ll|cccc}
    \toprule
    & Source & KFs & SR $\uparrow$ & Steps $\downarrow$ & Calls $\downarrow$ \\
    \midrule
    \multirow{2}{*}{\shortstack[l]{LIBERO-\\Plus}} & Event rule & 2.38 & 80.41 & \textbf{117.9} ($-$26.2\%) & \textbf{12.24} ($-$25.4\%) \\
    & VLM & 5.75 & 80.62 & 148.0 ($-$7.4\%) & 15.25 ($-$7.1\%) \\
    \midrule
    \multirow{2}{*}{RoboCasa} & Event rule & 1.87 & 79.75 & \textbf{179.1} ($-$36.3\%) & \textbf{11.66} ($-$35.3\%) \\
    & VLM & 5.52 & 80.00 & 209.5 ($-$25.5\%) & 13.56 ($-$24.8\%) \\
    \bottomrule
  \end{tabular}
  \end{adjustbox}
\end{table}

\subsection{Limitations}
\label{sec:supp-kf-limits}

The rule requires detectable events.
Gripper switches are available on any platform; contact onsets can be read in simulation but require force or tactile signals, or manual annotation, on a real robot (the key events of our real-robot task are all gripper switches).
The contact inference on RoboCasa depends on thresholds, and no key frame is detected in 200 of the 7,200 demonstrations (2.8\%).
Fine motions without contact, such as obstacle avoidance or passing through narrow spaces, are not selected as key frames; such events could be annotated manually or by a VLM without changing the method, although \cref{sec:supp-kf-vlm} shows that free-form VLM annotation costs efficiency because of its denser nodes.
Finally, the original-pace windows after events have fixed lengths and do not adapt to the specific motion.

\subsection{Manual Inspection}
\label{sec:supp-kf-check}

We first generate candidate key frames from gripper events and contact onsets, and manually inspect all candidate key frames before training.
Only a small number of key frames required minor adjustments of their positions; the inspected key frames are used both for the acceleration and for the anchor supervision.
This inspection is performed only when preparing the training data; at inference, AnchorWAM requires no key-frame annotation.

\section{Contribution of the Local Speed Term}
\label{sec:supp-speed}

The local speed term (\cref{eq:speed}) refines where and how much to accelerate.
The base stride depends only on the distance to the next anchor and cannot distinguish different kinds of motion within a segment;
the speed term uses the demonstrator's own motion, which is naturally fast in free space, to enlarge the stride further there, without any additional annotation ($\gamma=2$, $C_{\max}=2$, $S'_{\max}=5$).
Because it acts only outside the original-pace windows and its coefficient is at least 1, it leaves the fine motions around key events untouched.

\Cref{tab:supp-speed} compares the full model with a variant that uses only the base stride, both with anchor tokens.
On top of the base stride, the speed term reduces the control steps of successful episodes by another 4.5\% and 5.1\% on LIBERO-Plus and RoboCasa, while the success rate also rises by 1.83 and 1.67 points.
The base stride provides the bulk of the acceleration, already using 22.8\% and 32.9\% fewer steps than Fast-WAM in successful episodes.
The speed term complements it: the base stride uses the distance to the key frame to determine which intervals keep the original pace, and the speed term uses the demonstration's own motion to determine how much to accelerate the remaining intervals, improving efficiency without sacrificing success.

\begin{table}[t]
  \centering
  \small
  \caption{\textbf{Effect of the local speed term.}
  Both AnchorWAM variants use anchor tokens and otherwise identical settings.
  Steps are averaged over successful episodes, as in \cref{tab:ablation}; success rates use all episodes.}
  \label{tab:supp-speed}
  \setlength{\tabcolsep}{3pt}
  \begin{adjustbox}{max width=\linewidth}
  \begin{tabular}{l|cc|cc}
    \toprule
    \multirow{2}{*}{Stride} & \multicolumn{2}{c|}{LIBERO-Plus} & \multicolumn{2}{c}{RoboCasa} \\
    & SR $\uparrow$ & Steps $\downarrow$ & SR $\uparrow$ & Steps $\downarrow$ \\
    \midrule
    Fast-WAM                 & 70.04 & 159.8 & 71.50 & 281.1 \\
    Base stride              & 78.58 & 123.4 & 78.08 & 188.7 \\
    Base stride + speed term & \textbf{80.41} & \textbf{117.9} & \textbf{79.75} & \textbf{179.1} \\
    \midrule
    \textit{Gain of speed term} & \textit{+1.83} & \textit{$-$4.5\%} & \textit{+1.67} & \textit{$-$5.1\%} \\
    \bottomrule
  \end{tabular}
  \end{adjustbox}
\end{table}

\section{Choice of the Anchor Target}
\label{sec:supp-target}

To examine whether the gain from the anchor tokens comes from predicting the next key event rather than from generic auxiliary feature supervision, we keep everything else fixed and change only the target frame of the anchor tokens.
Besides the next key frame, we test the frame 32 demonstration frames ahead (truncated at the last frame), the current frame, and another randomly selected key frame from the same demonstration;
the variant without anchor tokens serves as a reference.
All variants use anchor-aware acceleration with the same labels, are trained for 20,410 steps with the same optimization settings (8 GPUs $\times$ 16 samples, learning rate $10^{-4}$ with cosine decay and 5\% warm-up), and are evaluated with the same protocol (2,000 LIBERO episodes and the full LIBERO-Plus).
For the current-frame target, the change $z^\star-z$ is always zero, so $\mathcal{L}_{\mathrm{delta}}$ is disabled.

\begin{figure*}[t]
  \centering
  \includegraphics[width=\linewidth]{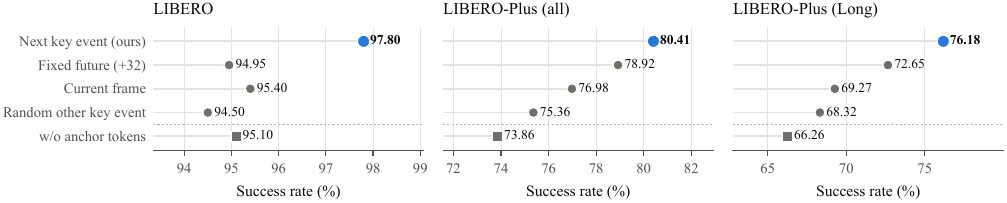}
  \caption{\textbf{Choice of the anchor target} (success rate, \%).
  All variants use anchor-aware acceleration and identical training and evaluation settings, and differ only in the target of the anchor tokens; the current-frame variant disables $\mathcal{L}_{\mathrm{delta}}$.
  The first row is the full model of \cref{tab:libero}, and the last row is the variant without anchor tokens in \cref{tab:ablation}.
  The horizontal axes differ across panels.}
  \label{fig:supp-target}
\end{figure*}

Predicting the next key event gives the highest success rate in all three evaluations (\cref{fig:supp-target}).
Replacing it with the fixed future frame lowers the success rate by 2.85, 1.49, and 3.53 points on LIBERO, LIBERO-Plus, and its Long tasks;
using the current frame as the target lowers the success rate by 3.43 and 6.91 points on LIBERO-Plus and its Long tasks, and using another randomly selected key event lowers it by 5.05 and 7.86 points.
On LIBERO-Plus, tokens supervised with any of these targets still outperform the variant without tokens, so generic feature supervision accounts for part of the gain.
However, on LIBERO-Plus, the success rate increases as the target moves from the current frame to a fixed future frame and to the next key event, and a key event that does not come next performs worse than the current frame in all three evaluations.
The gaps are largest on the Long tasks, which contain several grasps and placements, consistent with long-horizon tasks benefiting more from a target tied to the upcoming stage.

\section{Real-Robot Experiments}
\label{sec:supp-real}

\paragraph{Hardware and task.}
We use an AgileX PiPER 6-DoF arm with a parallel gripper (the data-collection platform has two arms; only the left one is used), controlled in joint space with absolute targets for the six joints and the gripper: the predicted trajectories use a 30\,Hz time axis and are linearly interpolated and sent at a nominal 200\,Hz through a 10\,Hz low-pass filter.
The inputs are images from a third-person camera and a left-wrist camera, each $224\times224$, placed side by side as a $224\times448$ image.
The task is to put three toys on the table one by one into a basket (instruction: \texttt{put the objects on the table into the basket}), and each demonstration contains six key events (three grasps and three releases).

\paragraph{Demonstrations and training.}
We collected 70 demonstrations with 69,649 frames.
Static frames are removed in preprocessing (the static segment at the end and pauses of at least 5 frames in between, with the threshold relaxed to 0.25$\times$ within 15 frames of a grasp), which deletes 3,338 frames and keeps 66,311; both methods use the same preprocessing.
Key frames are located from the gripper signal and checked manually.
\Cref{tab:supp-real-train} gives the training configurations.
Because the control frequency and the motion speed differ from those in simulation, the acceleration parameters also differ (\cref{tab:supp-real-accel}).
Static-frame removal keeps 95.2\% of the original frames; with anchor-aware acceleration in addition, traversing all demonstrations takes 35,847 control steps, 51.5\% of the original 69,649 frames and 45.9\% fewer than the 66,311 frames after static-frame removal alone.
These are statistics of the training labels, not closed-loop execution steps.

\begin{table}[t]
  \centering
  \footnotesize
  \caption{\textbf{Real-robot training configurations.}
  Both methods train for 20 epochs and are initialized from the Wan2.2-TI2V-5B video backbone and the pretrained action expert, without simulation weights.
  Both methods use the action encoding of AnchorWAM (\cref{sec:supp-action}) in joint space: the joint targets of a chunk are encoded relative to the chunk reference and decoded into absolute joint targets at inference. The asynchronous execution is described below.}
  \label{tab:supp-real-train}
  \setlength{\tabcolsep}{3pt}
  \begin{tabular}{l|cc}
    \toprule
    & Fast-WAM & AnchorWAM \\
    \midrule
    Training steps & 10,380 & 10,380 \\
    GPUs $\times$ batch & $8\times16$ & $8\times16$ \\
    Joint targets & chunk-relative & chunk-relative \\
    Acceleration & no & yes \\
    Anchor tokens & no & yes \\
    Execution & asynchronous & asynchronous \\
    \bottomrule
  \end{tabular}
\end{table}

\begin{table}[t]
  \centering
  \footnotesize
  \caption{\textbf{Acceleration parameters on the real robot and in simulation} (windows in frames).}
  \label{tab:supp-real-accel}
  \setlength{\tabcolsep}{3pt}
  \begin{tabular}{l|cc}
    \toprule
    & Real robot & Simulation \\
    \midrule
    Grasp window $R_1$ / $G$ & 36 / 18 & 24 / 12 \\
    Release window $R_1$ / $G$ & 12 / 12 & 8 / 4 \\
    Stride growth scale $R_0$ & 20 & 20 \\
    Stride bound & 4 & 3 \\
    Max.\ translation / joint step & 3\,cm / 0.15\,rad & 3\,cm / -- \\
    Speed term $\gamma$ / $C_{\max}$ & 2 / 2 & 2 / 2 \\
    \bottomrule
  \end{tabular}
\end{table}

\paragraph{Execution.}
In simulation, both methods execute a fixed $k$ steps per call. On the real robot, both use the same asynchronous execution.
While the current trajectory is executed, the model predicts the next chunk of 32 steps from the latest observation, and only the newest prediction is kept.
A new trajectory takes over after it is matched to the most recently sent joint targets and its already executed prefix is discarded; a quintic transition is inserted when a joint target would jump by more than 0.2\,rad.
The number of steps executed per chunk therefore varies, and the chunk reference is the target last sent to the controller before the prediction.
If the current trajectory is exhausted before the next one takes over, the robot holds its last target.
Model calls in \cref{tab:real} count the inference requests; because inference runs continuously during execution, they are roughly proportional to the completion time (about 0.66\,s per call for both methods).

\paragraph{Evaluation protocol.}
Each method is evaluated for 20 trials.
The initial object positions vary across trials, and for corresponding trials of the two methods we restore the same placement as closely as possible.
A trial succeeds if all three toys are placed in the basket within 60\,s of issuing the task, and fails otherwise; dropped objects may be picked up again, and a trial that completes within the limit still counts as a success.
The completion time is the wall-clock time from issuing the task to its completion, including retries and holds while waiting for the next trajectory.
Success rates use all trials, whereas completion time and model calls are averaged over successful trials.

\paragraph{Phases in \cref{tab:real}.}
We locate grasps and releases from the gripper signal, identify the corresponding static intervals from frame-by-frame video inspection and the end-effector logs, and verify their boundaries manually.
The grasp and place times are the durations for which the end-effector pose stays static around the corresponding event, ignoring the opening and closing motion of the gripper itself;
the remaining time is counted as transfer, including approach, transport, and retreat.
All times are wall-clock times on the robot, without estimating or subtracting inference time, and the times of the grasps and placements within a trial are summed.
For each method, the phase times and the total time are averaged over the same successful trials (15 for Fast-WAM and 18 for AnchorWAM), so the three phases sum to the total (3.0 + 3.1 + 34.0 = 40.1\,s and 3.1 + 2.8 + 20.4 = 26.3\,s).

\begin{table}[H]
  \centering
  \footnotesize
  \caption{\textbf{Definition of the phases} in \cref{tab:real}.}
  \label{tab:supp-phases}
  \begin{tabular}{l|p{0.68\linewidth}}
    \toprule
    Phase & Definition \\
    \midrule
    Grasp & Time for which the end-effector pose stays static around a gripper closing \\
    Place & Time for which the end-effector pose stays static around a gripper opening \\
    Transfer & The rest of the completion time, including approach, transport, and retreat \\
    \bottomrule
  \end{tabular}
\end{table}

\end{document}